\documentclass[preprint,12pt,numafflabel,numbers,sort&compress]{elsarticle}
\ifdefined\pdfminorversion\pdfminorversion=7\relax\fi
\usepackage[T1]{fontenc}
\usepackage{amsmath}
\usepackage{newtxtext,newtxmath}
\usepackage{booktabs,graphicx,tabularx,array,multirow}
\usepackage[paper=a4paper,margin=25mm,footskip=11mm]{geometry}
\usepackage{setspace,microtype,caption}
\usepackage{xcolor}
\definecolor{navy}{RGB}{21,71,90}
\usepackage[colorlinks=true,linkcolor=navy,citecolor=navy,urlcolor=navy]{hyperref}
\usepackage{url}
\newcommand{\R}{\mathbb{R}}

\newcommand{\diag}{\operatorname{diag}}

\newcommand{\dd}{\mathrm{d}}

\newcommand{\refdoi}[1]{\href{https://doi.org/#1}{\nolinkurl{doi:#1}}}

\newcommand{\norm}[1]{\lVert #1\rVert}

\newcommand{\Fref}[1]{Fig.~\ref{#1}}
\newcommand{\KBSnames}{Peng Zhao, Guanchu Lu, Hao Yu}
\newcommand{\KBSsztu}{Sino-German College of Intelligent Manufacturing, Shenzhen Technology University, \mbox{Shenzhen, Guangdong, China}}
\newcommand{\KBSkyushu}{Department of Chemical Engineering, Faculty of Engineering, Kyushu University, \mbox{744 Motooka, Nishi-ku, Fukuoka, 819-0395 Japan}}
\newcommand{\KBSemail}{\href{mailto:yuhao@sztu.edu.cn}{yuhao@sztu.edu.cn}}
\newcommand{\KBScontact}[1]{#1\enspace Hao Yu\quad\KBSemail}
\newcommand{\KBSauthors}[1]{%
  \author[sztu,kyushu]{Peng Zhao}%
  \author[sztu]{Guanchu Lu}%
  \author[sztu]{Hao Yu\corref{correspondence}}%
  \address[sztu]{\KBSsztu}%
  \address[kyushu]{\KBSkyushu}%
  \cortext[correspondence]{\KBScontact{#1}}%
}
\hypersetup{pdftitle={Joint learning of observation weights and directional penalties in physics-guided few-shot regression},pdfauthor={\KBSnames}}
\begin{document}
\hypersetup{linkcolor=navy,citecolor=navy,urlcolor=navy}

\begin{frontmatter}
\title{Joint learning of observation weights and\\directional penalties in physics-guided few-shot regression}
\KBSauthors{Corresponding author}

\begin{abstract}
Two observations with the same prediction error can support different physical corrections. A neural calibration layer jointly learns how much each observation should influence a fit and how strongly to penalize each correction, with a fixed number of fitted coefficients. The same operation acts on measurements, predictions and candidate corrections. A regularized refit then reveals where evidence for each correction accumulates or cancels as other features adjust. Two subnetworks exchange information through these conditional responses to set observation weights and directional penalties. Prediction on withheld source curves trains both decisions. On two batches of magnetic transients from six target materials, joint calibration reduced mean relative ripple error by 1.73\% with two calibration curves and 1.37\% with six compared with learned residual weighting using the same candidates. Grouped cross-curve residuals gave comparable accuracy when allowed both decisions. On a third batch, training with one set of directional scales across budgets and frequencies raised error by 0.04050 and 0.03361 percentage points. After joint training, replacing the final scales by source means for each budget and frequency preserved accuracy, whereas replacing observation weights increased error. In a separate composite plate simulation, a correction for contact geometry reduced temperature error when included in training but increased it when introduced only at prediction. The findings support learning both allocation decisions together and testing separately which outputs need to vary on a new task.
\end{abstract}
\end{frontmatter}
\setstretch{1.32}

\section{Introduction}\label{sec:intro}

A large prediction error is a poor guide to which parameter should change. Consider two segments of a measured curve with equally large errors. In the first segment, a change in a physical coefficient would move the curve in much the same way as a change in a learned feature. In the second, the same physical change would produce a response that the learned features struggle to reproduce. If the next experiment follows a different path, the two segments may carry very different information about the correction it needs. A calibration procedure has to decide how much each segment should count and which changes it should be allowed to support.

\begin{figure}[!htbp]
\centering\includegraphics{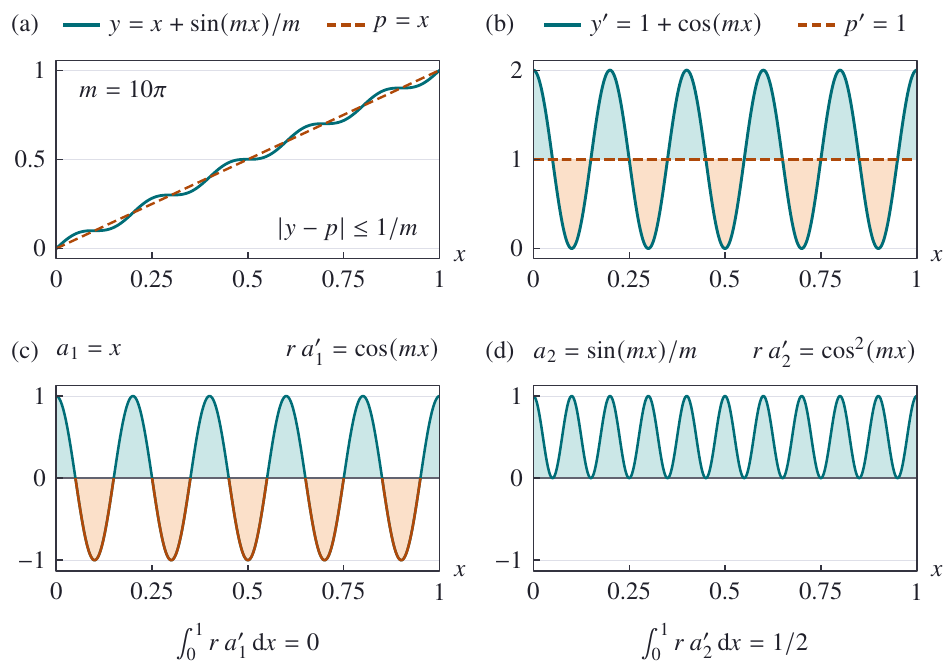}
\caption{Applying one operation to the relation, approximation and candidate corrections. At $m=10\pi$ the values are close (a), but their derivatives differ (b). Contributions to a slope update cancel over complete periods (c). Contributions to an amplitude update add (d). The construction is analytic.}\label{fig:contrast}
\end{figure}

A simple example shows how to put these decisions on a common footing. Let $m=2k\pi$ for a positive integer $k$. On $[0,1]$ consider an unknown relation $y$ and its approximation $p$,
\begin{equation}\label{eq:toy}
 y(x)=x+\frac{\sin(mx)}{m},\qquad p(x)=x .
\end{equation}
The curves approach each other uniformly as $m$ increases. Apply the same operation, differentiation, to both. Their difference in slope is $r(x)=\cos(mx)$, with amplitude one at every $m$. Suppose only one adjustment is affordable. A slope correction $a_1=x$ and an oscillatory correction $a_2=\sin(mx)/m$ give very different answers when subjected to that same operation,
\begin{equation}\label{eq:toydot}
 \int_0^1 r(x)a_1'(x)\,\dd x=0,\qquad
 \int_0^1 r(x)a_2'(x)\,\dd x=\tfrac12 .
\end{equation}
The first response cancels across positions. The second has the same sign as the discrepancy wherever either is nonzero (\Fref{fig:contrast}). A position with a large slope error can support either sign of a slope adjustment, depending on its phase. The product of a discrepancy and a candidate response tells a different story from the magnitude of either one.

Differentiation is useful here because the example specifies the missing part. A measurement rarely affords this luxury. Sampling at the zeros of the sine would conceal the oscillation altogether. Numerical differentiation would amplify noise. A practical operation needs a scale fixed by the measurement and a way to check whether the differences it exposes help on another input. Training with derivatives and physical residuals provides ways of giving such quantities predictive relevance \cite{sobolev,raissi,karniadakis}. The question here is how the exposed difference should guide a subsequent fit when the physical model itself is incomplete.

This question arises in few-shot regression when the label is an experimental trajectory. A single trajectory supplies many time samples, often with nearly repeated local behavior. A new excitation can change the history of the system and with it the relations among those samples. In magnetic characterization, a flux reversal can separate two response components that track each other along a monotone branch. Minor loops depend on excitation history and operating conditions \cite{stop,minor,stopreview}. A physical reference can represent some of that history. A neural encoder trained on other materials can represent some of the same variation. Their overlap makes it difficult to interpret the size of an individual term as evidence for changing it.

Several established tools address parts of this problem. A physical model can supply the mean of a regression or a set of adjustable basis functions. P-ALPaCA combines a nominal model with learned features and adapts their coefficients jointly \cite{palpaca}. Differentiable regression transfers information from held-out examples to a feature extractor \cite{r2d2}. A separate network can learn coefficient penalties from a few observations \cite{iwata}. Sample reweighting can direct updates toward observations that lower validation loss \cite{ren,mw}. In a hybrid system these choices interact. Giving a segment more weight can favor an adjustment already well represented by the encoder. Relaxing the penalty on a physical term can give a single atypical segment substantial influence. A useful link between the decisions should indicate which observations distinguish one response from its alternatives.

The difficulty is easiest to see when a weak oscillation recurs in several curves. Increasing the weight of its peaks will help only if the fit can reproduce the oscillation on a new curve. Making an oscillatory correction inexpensive may instead fit an isolated disturbance. The distinction is visible in products such as those in Eq.~\eqref{eq:toydot}, provided the candidate response is evaluated after the other features have had a chance to adjust. This suggests learning the influence of an observation together with the cost of the changes it supports. A further question then arises. If a decision helps train the model, must its value still be inferred anew for each task?

The proposed neural calibration layer assigns a weight to each transformed observation and a penalty to each synthesized direction. Both enter the same regression, with a fixed budget of fitted coefficients. To connect the two decisions, a regularized refit acts on the discrepancy and on every candidate response. The resulting conditional response matrix identifies which observations can still distinguish each correction. One subnetwork gathers evidence from those observations for each direction. A second uses the evidence returned by the directions to adjust the observation weights. Prediction on whole curves withheld from calibration trains the pair.

One comparison illustrates the distinction. On a fresh batch of magnetic transients with two calibration curves, globally shared scales gave a mean relative ripple error of 4.22907\%. Allowing scales to adapt during training reduced it to 4.18857\%. Replacing the final scales by source averages for the same budget and frequency then gave 4.18138\%. Separate comparisons with alternative connections test how much the conditional responses add to joint learning. A simulated composite plate illustrates how the effect of a known contact correction depends on whether it enters the solver during training or only at prediction.
\section{Related work}\label{sec:prior}

\subsection{What a physical term contributes after refitting}

A basic issue in calibrating a computer model is that changing a parameter and adding a discrepancy function can explain similar deviations from data \cite{kenoh,bryn}. This ambiguity also appears in neural models that add a learned correction to a physical simulator \cite{aph}. Industrial soft sensors and knowledge-based manufacturing models illustrate why keeping an interpretable component is attractive even when only the final output can be checked \cite{yu,yil}. The distinction between a fitted contribution and a physical parameter matters here. A coefficient can lead to accurate predictions without identifying a unique physical cause.

Overlap is an architectural issue as well. A model with parallel linear and deep pathways can assign related functions to either pathway \cite{wide}. Semi-structured regression separates specified effects from neural features by projecting the latter \cite{sddr}. In system identification, projection penalties and orthogonality by construction restrict the overlap of a physics model and its neural augmentation \cite{gyorok,orthophys}. The present construction keeps overlap in the final regression. A regularized fit to the retained features measures how much of each candidate they can reproduce. The remainder is used as evidence in a neural decision. It is possible for a candidate to receive a nonzero coefficient even when the remainder is small.

The same distinction arises when combining predictions. Stacking estimates a combination from predictions made on withheld data \cite{wolpert,breiman}. Mixtures of experts and feature-weighted stacking allow input-dependent combinations \cite{jacobs,fwls}. PhysicsGate learns when to use physical relationships in descriptor-based prediction \cite{zhou}. Here a candidate enters a design matrix before its coefficient has been estimated. Several responses can have identical point predictions at the prior mean and still generate different corrections after calibration. The question is how the next fit should change in response to evidence on the support curves.

\subsection{Learning a regression rule from related tasks}

Few-shot learning can transfer an initialization for gradient updates \cite{maml}, a representation of a context set \cite{garnelo}, or a kernel and an associated prior \cite{wilson,nguyen}. Closed-form classifiers and differentiable optimization layers allow the outer objective to supervise an inner fit directly \cite{r2d2,opt}. In regression, ALPaCA learns features and priors for online Bayesian linear updates \cite{alpaca}. P-ALPaCA places nominal physical and learned features in a common adaptation problem and addresses redundancy between them \cite{palpaca}. These works already establish the main ingredients of a hybrid readout. A comparison that gives only one method a nominal model or a fitted physical basis would confound the learning rule with access to knowledge.

The closest parallel on the coefficient side is task-specific regularization. Iwata et al. generate penalties from a task's training set and fit a regularized linear model \cite{iwata}. A separate decision arises on the observation side. Two tasks can supply the same number of labels and still differ greatly in where the informative measurements lie. Here one prediction loss trains the distribution of influence across measurements together with the penalties on the corrections they support. This choice also distinguishes the proposed allocation rule from jointly fitting physical and learned coefficients in P-ALPaCA \cite{palpaca}.

Adaptation can also change the basis. Functional basis layers learn projections from curves \cite{yao}. Meta-SPINN conditions a representation with radial basis functions on physical task parameters, including a variant with shared centers \cite{spin}. Meta-LSQ uses value and derivative observations in a closed-form inner problem \cite{metalsq}. These examples motivate separating three effects in a few-shot fit. A changed basis can expand or rotate a span. A changed scale can reallocate shrinkage within a span. A changed observation weight can favor one region of the data over another. Only the first effect requires a change in the final response space.

\subsection{Weighting observations and constraints}

Robust estimation controls the influence of large residuals \cite{huber}. Learning to reweight examples uses the effect of an update on a validation loss \cite{ren}. Meta-Weight-Net learns a map from an example's loss to its weight \cite{mw}. In physics-informed learning, gradient imbalance across objectives has motivated adaptive balancing \cite{pathology}, trainable point weights \cite{self}, and meta-learned loss functions \cite{psaros}. A common difficulty is that an error measured after fitting a curve can understate what would happen on another curve. Leaving out an entire trajectory gives a practical source of evidence in a small calibration set, even with just two trajectories.

Joint sample and feature selection predates the present problem \cite{mri}. Neural message passing also has a long history \cite{gilmer}, including on bipartite graphs linking constraints to variables in an optimization problem \cite{gasse}. Table~\ref{tab:position} locates the specific design choice examined here. The entries of the bipartite relation describe what a candidate can still change after a competing model has refitted. Edges are computed from the support problem. Their magnitudes determine where information travels, and signed response statistics enter the neural units. The resulting outputs govern a regression evaluated on a different curve.

\begin{table}[!htbp]\centering\small
\caption{Where the calibration decision enters. Rows describe the cited formulations and the proposed model.}\label{tab:position}
\begin{tabularx}{\linewidth}{@{}p{.255\linewidth}XX@{}}\toprule
Method & Information used & Decision learned or fitted \\
\midrule
P-ALPaCA \cite{palpaca} & Nominal dynamics and learned features & Coefficients in a joint Bayesian update \\
Task regularization \cite{iwata} & Training set of a new task & Coordinate penalties in linear regression \\
Example weighting \cite{ren,mw} & Validation gradients or losses & Influence of training examples \\
Meta-SPINN \cite{spin} & Parameters of a differential equation & Parameters of a radial basis representation \\
Joint calibration & Discrepancies and responses after a common refit & Observation weights and directional penalties learned from withheld curves \\
\bottomrule\end{tabularx}
\end{table}

\subsection{Prediction from a known excitation}

Operator learning seeks maps between functions using neural representations \cite{deeponet,operator,fno} or kernels \cite{chen,batlle}. Physical constraints can supervise these maps \cite{pino}. With limited labels, transfer across domains and physics-based generation of examples provide other ways to exploit prior information \cite{hu,ma}. In the present setting, a full excitation is available at prediction time. A new condition supplies a few labeled curves for fitting a small linear readout. This setting separates the information available along an input path from the number of paths with measured responses.

Magnetic hysteresis provides an experimental example with a natural observation scale. Dynamic models capture the dependence of field on the evolution of flux \cite{dynamic,steady}. The MagNet program has documented how measurements, operating conditions and benchmark design affect data-driven magnetics \cite{whymag,howmag}. Recent work models transient excitation, recursive field inference and short histories \cite{kwon,magnetx,rhino,maglearnx}. The transient release supplies waveforms at specified nominal frequencies \cite{magdata}. A period therefore has a physical meaning common to the measurements, the reference and the predictor. The evaluation below asks for a previously unobserved field on a whole path. Methods receiving measured field history or designed for causal prediction face different information conditions.
\section{Joint allocation from a common measurement operation}\label{sec:construction}

\subsection{Information available at calibration}

A task consists of a condition and a collection of input--response curves. Its support set is $\mathcal S=\{(x_i,\mathcal O_i y_i)\}_{i=1}^{n}$, where $\mathcal O_i$ extracts the measured positions. The input $x_i$ is available on its entire grid. A query supplies $x_\ast$ with no part of $y_\ast$. During training on source conditions, query responses supply the objective after the support fit. At a target condition, one support fit serves every query. A shift of the input along its time axis is allowed. Using the measured output of an earlier query to update the fit is excluded.

A physical model fitted to $\mathcal S$ supplies the reference $h_0(x)$. Let $\Psi(x)$ be the neural features and $\mu$ their source prior. The starting prediction in the calibration coordinates is $h_{\rm b}(x)=h_0(x)+\Psi(x)\mu$. A correction is a function of a new input, multiplied by a coefficient fitted to $\mathcal S$. Throughout the paper a \emph{direction} means the change in response produced by a unit change in such a coefficient, holding the design fixed. It need not correspond to a physical parameter. A delayed reference response, for example, is a direction even when the fitted model contains no explicit relaxation time.

Denote the retained directions by $\Phi$ and a bank of candidate directions by $\mathcal P$. A linear operation $T_i$ acts on a sampled response or on each column of a sampled response matrix. Its normalization can depend on the support curve. Once computed, the same normalization is used for every operand on that curve. For a common scale $\rho>0$, stack the results over the support set,
\begin{equation}\label{eq:stack}
\begin{aligned}
 r_i&=\rho^{-1/2}T_i\mathcal O_i\{y_i-h_{\rm b}(x_i)\},\\
 A_i&=\rho^{-1/2}T_i\mathcal O_i\Phi(x_i),\qquad
 P_i^{\,0}=\rho^{-1/2}T_i\mathcal O_i\mathcal P(x_i),\\
 (r,A,P^0)&=\operatorname{stack}_{i=1}^n(r_i,A_i,P_i^{\,0}).
\end{aligned}
\end{equation}
The columns of $A$ include their prior scales. The operation can stack several measurements of a signal. An observation row $t$ may therefore identify a centered sample or a local contrast at a sample. A weight on a row specifies the influence of a transformed residual. Two rows derived from one sensor reading need not have the same weight.

\subsection{Why the two decisions interact}\label{sec:joint}

Suppose the candidate bank supplies $J$ directions $Q=[q_1,\ldots,q_J]$ for the final regression. Each $q_j$ is a mixture of normalized responses specified in Section~\ref{sec:mix}. The budget counts the columns of $A$ and $Q$ together. Given positive observation weights $w_t$ and directional penalties $\lambda_j$, the calibration layer solves
\begin{equation}\label{eq:joint}
 (\widehat b,\widehat\delta)=\arg\min_{b,\delta}
 \left\{\sum_t w_t(r_t-A_{t\cdot}b-Q_{t\cdot}\delta)^2
      +\norm{b}^2+\sum_{j=1}^J\lambda_j\delta_j^2\right\}.
\end{equation}
A larger $w_t$ makes a local mismatch more costly. A smaller $\lambda_j$ gives the fit more freedom to change the prediction along $q_j$. Neither changes the number of coefficients.

Let $Z=[A,Q]$ have rows $\chi_t^\top$, let $\widehat u=(\widehat b^\top,\widehat\delta^\top)^\top$ and let $\iota_j$ select the coordinate of $\widehat\delta_j$. Write $W=\diag(w)$, $\Lambda=\diag(\lambda)$ and $G_\Lambda=Z^\top W Z+\diag(I,\Lambda)$. For a query design $Z_\ast$ before output filtering, partial differentiation of the normal equations at fixed designs gives
\begin{equation}\label{eq:sensitivity}
\begin{aligned}
 \frac{\partial(Z_\ast\widehat u)}{\partial w_t}
 &=Z_\ast G_\Lambda^{-1}\chi_t(r_t-\chi_t^\top\widehat u),\\
 \frac{\partial(Z_\ast\widehat u)}{\partial\lambda_j}
 &=-Z_\ast G_\Lambda^{-1}\iota_j\widehat\delta_j .
\end{aligned}
\end{equation}
The same inverse determines how a local error and a change in a penalty reach the query. A segment can lose influence if the directions that distinguish it are expensive. The fitted coefficient that makes relaxing a penalty worthwhile depends in turn on the weights assigned to the observations. These partial derivatives hold the other outputs fixed. Even subnetworks with no explicit messages can learn interdependent decisions through the common prediction loss.

\subsection{What remains when the other features can respond}

Before either allocation is known, the network needs a common reference for comparing candidates. Set the row weights to one and consider one candidate at a time with unit penalty. This auxiliary fit measures a candidate's response in the presence of the retained features. The final regression in Eq.~\eqref{eq:joint} uses all synthesized directions together.

Consider a single candidate $p$ alongside the retained block $A$. For a trial coefficient $c$, let the retained coefficients $b$ adjust freely under a unit ridge penalty. The profiled problem has a useful closed form \cite{ridge,gpml},
\begin{align}
 K&=(A^\top A+I)^{-1},\qquad M=I-AKA^\top,\label{eq:maker}\\
 b(c)&=KA^\top(r-pc),\label{eq:refit}\\
 \min_b\{\norm{r-Ab-pc}^2+\norm{b}^2+c^2\}
 &=(r-pc)^\top M(r-pc)+c^2 .\label{eq:profile}
\end{align}
Expanding the quadratic in $c$ identifies two properties of the candidate. The coefficient is driven by $p^\top Mr$ and opposed by $1+p^\top Mp$. With $e=Mr$ and $d=Mp$, the change from adding the candidate to the fitted response on the support is
\begin{equation}\label{eq:influence}
 \widehat c=\frac{p^\top e}{1+p^\top Mp},\qquad
 A\{b(\widehat c)-b(0)\}+p\widehat c=d\widehat c .
\end{equation}
A conspicuous term $p\widehat c$ may cause little net change. The retained features adjust in the opposite direction by $-AKA^\top p\widehat c$. The same calculation at a new input gives the net change in the correction before any fixed output filter,
\begin{equation}\label{eq:querynet}
 \Delta_\ast=\left(p_\ast-A_\ast KA^\top p\right)\widehat c .
\end{equation}
Here $A_\ast$ and $p_\ast$ evaluate the functions in the corresponding coefficient coordinates on the query grid. The term in parentheses uses no query label. Its size can differ greatly from that of $d$. Consequently a good fit to the observed contrast need not reduce prediction error. Only the outer loss tests that transfer.

The identity $M=(I+AA^\top)^{-1}$ shows why the constraint on the competing features matters. Along a left singular vector of $A$ with singular value $s$, the remainder is scaled by $1/(1+s^2)$. A component orthogonal to the column space passes unchanged. With a finite ridge penalty $M$ is generally not idempotent, and $p^\top Mp$ differs from $\norm{Mp}^2$. Treating the remainder as a hard projection would erase weakly constrained responses that the competing features can express only by using large coefficients.

\subsection{A relation between positions and possible corrections}\label{sec:relation}

The network uses the calculation for all candidates at once. For column $\ell$ of $P^0$, define a normalized direction $p_\ell$ and its conditional response $d_\ell$ by
\begin{equation}\label{eq:D}
 s_\ell=\sqrt{\max\{(p_\ell^0)^\top M p_\ell^0,10^{-12}\}},\qquad
 p_\ell=p_\ell^0/s_\ell,\qquad D=MP,\quad d_\ell=Mp_\ell .
\end{equation}
The same divisors rescale the candidate functions on every query. This convention gives each nondegenerate column unit conditional quadratic form. If a candidate vanishes on the support, it provides no response link. In computation a single factorization of $I+A^\top A$ suffices for both $r$ and $P^0$. No dense matrix of order equal to the number of observations is formed.

Two decompositions of the signed evidence follow from the symmetry of $M$,
\begin{equation}\label{eq:decomp}
 p_\ell^\top e=d_\ell^\top r
 =\sum_{i=1}^n\sum_{t\in i}d_{t\ell}r_t .
\end{equation}
Equation~\eqref{eq:decomp} gives a reason to retain row information. If two paths contribute $+u$ and $-u$, their sum is zero, as it would be if both contributions vanished. The first case suggests disagreement across paths. The second contains no directional evidence at all. An aggregate inner product cannot tell them apart. The design below keeps both a measure of agreement across paths and a record of where each candidate survives. It also uses $d_\ell^\top e$ as an additional feature. This latter quantity involves $M^2$ and is distinct from the numerator in Eq.~\eqref{eq:influence}.
\section{A neural calibration layer with two allocation decisions}\label{sec:network}

\begin{figure}[!htbp]\centering
\includegraphics{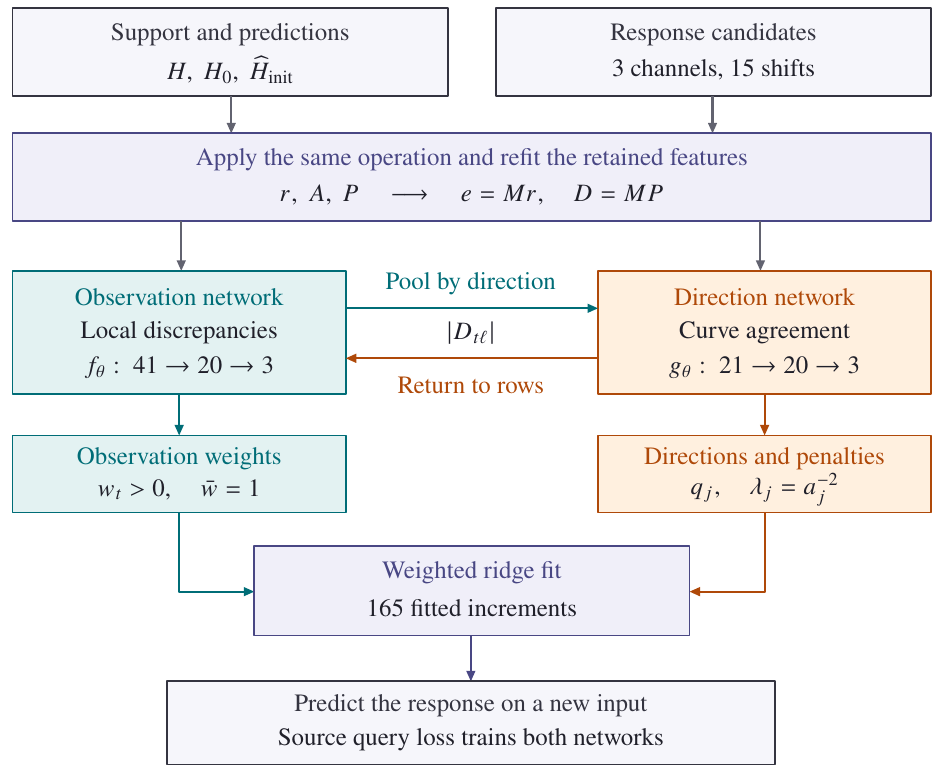}
\caption{Joint allocation for a single regression. The conditional responses carry one message in each direction. Observation weights determine the cost of local errors. Scales determine the penalty on each synthesized direction. Only source training uses the measured query response. Dimensions refer to the curve experiment.}\label{fig:architecture}
\end{figure}

The layer in \Fref{fig:architecture} uses the same discrepancy twice. At an observation, it asks which corrections can change the response there. For a direction, it asks whether the discrepancy supports a consistent change across curves after accounting for the sign of the response. A rectangular matrix $D$ supplies both views. Its rows index transformed observations and its columns index candidates. Shared networks aggregate along these two axes to predict the weights and penalties in Eq.~\eqref{eq:joint}. A new support curve adds rows without requiring extra network parameters.

\subsection{Local evidence and agreement across curves}

A support observation can look reliable because it helped determine the fit used to assess it. To reduce this circularity, a preliminary model is fitted after withholding each support curve in turn. Its response on the omitted curve provides a second error at the same position. With two support curves the two fits simply exchange roles. With six curves each fit uses five. The normalization constants, physical reference and preliminary regression are recomputed within each fold. All observations return to the final weighted fit. The omitted curve is part of the calibration set throughout.

Write $u_t$ for local features common to the response-conditioned model and the strongest controls. They describe the position, the input and reference, residuals from the preliminary fit, and transfer errors from the omitted-curve fits. For a candidate $\ell$ and curve $i$, form
\begin{equation}\label{eq:curve}
 h_{i\ell}=\sum_{t\in i}d_{t\ell}r_t,\qquad
 g_{i\ell}=\sum_{t\in i}d_{t\ell}e_t,\qquad
 \kappa_\ell(h)=
 \frac{|\operatorname{mean}_i h_{i\ell}|}
 {\operatorname{RMS}_i(h_{i\ell})+10^{-14}} .
\end{equation}
Equal contributions of opposite sign have zero agreement. Equal nonzero contributions of the same sign give agreement near one. Both $\kappa_\ell(h)$ and $\kappa_\ell(g)$ enter the direction features. Their inclusion lets the model distinguish a repeated mismatch from one concentrated on a single trajectory. With as few as two trajectories, agreement provides a noisy predictor and carries no significance level.

The local response features summarize the loading of nearby rows on a family of candidates. Let $k$ index a channel and $j$ index a shift, so $\ell=(k,j)$. For each row and channel, the network reads the norm of $(d_{t,kj})_j$ and summaries of $d_{t,kj}(d_{kj}^{\top}e)$. Those summaries include a signed sum aligned with $e_t$. This retains information about constructive and opposing changes before normalizing the links by magnitude. Supplementary Sections S2--S4 specify all features, constants and transformations.

\subsection{Two messages through the conditional response matrix}\label{sec:messages}

A candidate can act over many positions, and a position can support many candidates. Two normalizations of the same array express these different neighborhoods,
\begin{equation}\label{eq:links}
 L_{t\ell}=\frac{|d_{t\ell}|}{\max\{\epsilon,\sum_s |d_{s\ell}|\}},\qquad
 B_{t\ell}^{\rm ret}=\frac{L_{t\ell}}{\max\{\epsilon,\sum_v L_{tv}\}},\qquad
 \epsilon=10^{-12}.
\end{equation}
Column normalization prevents candidates with large overall responses from receiving more total weight by construction. The return normalization makes the incoming messages at an active row a weighted average. Signs enter through the features in Eq.~\eqref{eq:curve} and their local counterparts. Reversing a sign does not, by itself, disconnect an edge.

Let $\xi_t$ contain the local response features and $\zeta_\ell$ contain the direction features. With two shared multilayer perceptrons $f_\theta$ and $g_\theta$, the computation is
\begin{align}
 z_t&=f_\theta([u_t,\xi_t])\in\R^3,&
 m_\ell&=\sum_t L_{t\ell}z_t,\label{eq:outward}\\
 (v_\ell,b_\ell,c_\ell)&=g_\theta([\zeta_\ell,m_\ell]),&
 o_t&=z_{t1}+\sum_\ell B_{t\ell}^{\rm ret}c_\ell .\label{eq:return}
\end{align}
The first coordinate of $z_t$ is a local vote. Its other coordinates can affect the observation weight only after aggregation at the directions. The three outputs at a direction control mixing, scale and the return message. The network executes Eqs.~\eqref{eq:outward}--\eqref{eq:return} once. It does not iterate the messages until the weighted solution settles. A single pair of outputs is used for all queries under that calibration.

Define $\sigma_\tau(x)=\tau\tanh(x/\tau)$. With $N$ transformed rows, the observation weights are
\begin{equation}\label{eq:weights}
 w_t=N\frac{\exp\{\sigma_{2.5}(o_t)\}}{\sum_s\exp\{\sigma_{2.5}(o_s)\}} .
\end{equation}
The mean weight is one. Without this normalization a common shift in all weights could act as a change in the global penalty. Even with normalization, changing their distribution can alter the effective complexity of a fit. Section~\ref{sec:penalty} examines this effect separately.

\subsection{Response mixing and directional regularization}\label{sec:mix}

For each shift, the network forms one direction from several candidate channels. The two learned offset arrays $\gamma$ and $\eta$ are common to all tasks of a given trained model. The task-dependent logits $v_{kj}$ and $b_{kj}$ come from Eq.~\eqref{eq:return}. For adaptive mixing,
\begin{align}
 \pi_{kj}&=\operatorname{softmax}_{k}\{\sigma_{3}(v_{kj}+\gamma_{kj})\},\label{eq:proportion}\\
 a_j&=\sqrt{10}\exp\!\left[\sigma_{2.5}\!\left(
        \sum_k \pi_{kj}(b_{kj}+\eta_{kj})\right)\right],\label{eq:scale}\\
 q_j&=\sum_k \pi_{kj}p_{kj},\qquad
 X=[A,\ a_1q_1,\ldots,a_Jq_J] .\label{eq:comb}
\end{align}
The channel proportions sum to one for each shift. Directional scales are positive. A signed coefficient in the final regression can still reverse the effect of a synthesized column. All $K_{\rm ch}J$ candidates can inform the network, but only $J$ coefficients are fitted for them. In this experiment $K_{\rm ch}=3$ and $J=15$.

A constrained version shares the final mixing proportions across tasks. It replaces $\pi_{kj}$ in Eq.~\eqref{eq:comb} by $\bar\pi_{kj}=\operatorname{softmax}_k\{\sigma_3(\gamma_{kj})\}$. Equation~\eqref{eq:scale} still uses the task-dependent proportions internally to pool scale proposals. This distinction matters in reproducing the comparison. Sharing a channel mixture fixes the rule for composing a column. The underlying responses and their normalizations continue to depend on the new condition. The network continues to predict the observation weights and direction scales.

For $W=\diag(w)$, the readout solves
\begin{equation}\label{eq:fit}
 \widehat\beta=\arg\min_\beta\left\{
 \norm{W^{1/2}(r-X\beta)}^2+\norm{\beta}^2\right\}
 =(X^\top WX+I)^{-1}X^\top Wr .
\end{equation}
Equation~\eqref{eq:fit} implements Eq.~\eqref{eq:joint} by a change of variables. For $\delta_j=a_j\beta_j^{\rm dir}$, the fitted response is $q_j\delta_j$ and the unit penalty on $\beta_j^{\rm dir}$ becomes $\lambda_j\delta_j^2$ with $\lambda_j=a_j^{-2}$. Mixing determines the composition of a column. Its scale determines how freely the fit can use it. A positive scale preserves the column span. A change in mixture can also have little effect when the responses nearly coincide.

\subsection{Training through the fitted response}\label{sec:training}

For an input $x_\ast$, let $X_\ast$ denote the response functions with the directions, order and normalization determined by the support. Evaluation uses those functions on the original grid, before the stacking in Eq.~\eqref{eq:stack}. With a fixed linear output operation $\mathcal F$ on the correction, the prediction in normalized units is
\begin{equation}\label{eq:predict}
 \widehat y_\ast=h_0(x_\ast)+
 \mathcal F\{\Psi(x_\ast)\mu+X_\ast\widehat\beta\}.
\end{equation}
The initial physical response is outside the filter. A physical column included in $X_\ast$ is an adjustment to the reference and passes through the same filter as the neural correction.

Let $\mathcal R$ extract the target response on the original grid. An episode includes a support set and a query set $\mathcal Q$ of different curves at the same condition. The training objective for the allocation networks is
\begin{align}
 \mathcal L_{\rm q}
 &=\frac{100}{|\mathcal Q|}\sum_{i\in\mathcal Q}
 \frac{\norm{\mathcal R(\widehat y_i-y_i)}}{\norm{\mathcal R y_i}},\label{eq:loss}\\
 \mathcal L
 &=\mathcal L_{\rm q}
 +\frac{0.002}{N}\sum_{t=1}^N(\log w_t)^2
 +\frac{0.003}{J}\sum_{j=1}^J\left(\log\frac{a_j}{\sqrt{10}}\right)^2 .\label{eq:train}
\end{align}
The two penalties discourage extreme allocations. The primary loss weights each query curve equally. A denominator for each curve prevents high-amplitude excitations from dominating a pooled sum of squares. The evaluation uses the same relative response metric, with no allocation penalties.

For clarity, let $G=X^\top WX+I$ and $f=r-X\widehat\beta$. When the support and frozen features are fixed, differentiating Eq.~\eqref{eq:fit} gives
\begin{equation}\label{eq:differential}
 G\,\dd\widehat\beta=
 (\dd X)^\top Wf+X^\top(\dd W)f-X^\top W(\dd X)\widehat\beta .
\end{equation}
An observation update changes $\dd W$. A direction update changes both $\dd X$ and the direct evaluation term $(\dd X_\ast)\widehat\beta$ in the query. These paths make the loss sensitive to how an observed discrepancy transfers to a different excitation. Gradients pass through the Cholesky solve and the query evaluation. The preliminary physical fit, the encoder, the construction of $D$ and the omitted-curve fits are fixed during this stage. The algorithm in Table~\ref{tab:steps} summarizes the distinction between training a rule and fitting a new task.

\begin{table}[!htbp]\centering\small
\caption{Training and applying the calibration network. Each pass over the support uses only labeled support curves.}\label{tab:steps}
\begin{tabularx}{\linewidth}{@{}lX@{}}\toprule
Stage & Computation \\
\midrule
Support & Fit the reference and preliminary coefficients. Omit each curve in turn to obtain transfer errors. Restore the full support. \\
Responses & Transform the discrepancy and the candidate and retained functions. Factor $I+A^\top A$ once and compute $e,D$ and the two link normalizations. \\
Allocation & Evaluate the observation network, pool its outputs, evaluate the direction network and return one message. Construct $W$ and $X$. \\
Calibration & Solve Eq.~\eqref{eq:fit}. Keep all support transformations and fitted coefficients fixed for subsequent inputs. \\
Prediction & Compute the same response functions from a new input. Evaluate Eq.~\eqref{eq:predict} without its measured response. \\
Source only & Compare with the withheld responses. Backpropagate Eq.~\eqref{eq:train} and update both networks and their shared offsets. \\
\bottomrule\end{tabularx}
\end{table}
\section{Experimental design}\label{sec:experiment}

\subsection{An experimental curve as the unit of calibration}

The experiments use measured transients from the public Princeton MagNet release \cite{magdata}. A condition fixes material, temperature and nominal excitation frequency. Flux density $B$ is the input and magnetic field $H$ the measured response. A trained model receives two or six calibration curves from that condition and predicts $H$ for another excitation at the same condition. Calibration reads every fourth $H$ value starting at index zero. Full-resolution $B$ is available on both calibration and query curves. No measured $H$ history accompanies a query. The task describes offline prediction for a specified excitation, including later values of $B$.

The main tests use 500 kHz records sampled at 16 MHz. Each of their 3,216 samples belongs to a measured transient. One calibration path supplies 804 field values, so two paths provide 1,608 labeled values and six provide 4,824. Experimental scarcity concerns the number of independent excitations that can be labeled at a target condition. Consecutive values within a path share its history. Treating these values as independent examples would both overstate the evidence and obscure the cost of obtaining a new trajectory.

\subsection{The shared measurement operation}\label{sec:filter}

PWM excitation introduces a nominal period. To examine changes within that period, define $\mathcal R_L$ by subtracting a centered period average. For even $L$ and $l=L/2$, its value at a valid center is
\begin{equation}\label{eq:filter}
 (\mathcal R_L z)_t=z_t-\frac{1}{L}
 \left\{\frac{z_{t-l}+z_{t+l}}{2}+\sum_{v=-l+1}^{l-1}z_{t+v}\right\}.
\end{equation}
For odd $L$ the mean uses $L$ consecutive samples of equal weight. The native period contains 32 intervals at 500 kHz and 20 at 800 kHz. On the sparse grid the period lengths are eight and five. The score uses valid centers of the native grid. At 500 kHz this gives 3,184 response values per query. The ripple contains all variations passed by the filter, including measurement noise. This definition does not assume that every transient repeats exactly.

The support operator combines the level of variation across the curve with the variation within a period. For normalized field $y_i$ on the sparse grid, let $C_i$ subtract the temporal mean and let $\omega_i=1/\max\{0.1,\operatorname{RMS}(y_i)\}$. Set
\begin{equation}\label{eq:T}
 T_i z=\omega_i\begin{bmatrix}
 C_i z\\ \sqrt{32768}\,\mathcal R_{L/4} C_i z
 \end{bmatrix},\qquad \rho=8N .
\end{equation}
Here $L$ is the native period and $N$ counts all stacked rows. The first block retains the variation of the centered field. The second emphasizes differences at the scale used for scoring. The multiplier, the base ridge scale and the measurement grid are shared by the competing allocation rules. At 500 kHz each support curve contributes $804+796=1600$ rows. Operations on a measured $H$ always respect the available grid. Filtering and subsampling need not commute.

\subsection{Building the physical and learned directions}

Three static functions of flux, four bounded memory elements and eight local increments form the 15-term physical reference. Each memory element accumulates flux changes up to a prescribed bound and releases its state under reversal. This follows the logic of stop models for hysteresis \cite{stop,stopreview}. The coefficients of all 15 terms are fitted together on the sparse support. The predictor receives their individual contributions as well as the flux descriptors. The neural encoder has a 45-dimensional input, a learned linear projection of width 45, a hidden layer of width 32 and 165 outputs with Gaussian error linear activations \cite{gelu}. The backbone and its prior contain 9,107 parameters, fixed during the allocation experiments. Supplementary Section S1 details the input history and normalization.

A preliminary readout uses 150 learned increments and 15 scaled physical functions. All 165 neural outputs contribute to the prior mean. The preliminary fit gives a response $\widehat H_{\rm init}$ at the native positions from $B$ and the sparse labels alone. Define a bank of input-dependent functions by applying the same period contrast and shifts to three signals,
\begin{equation}\label{eq:bank}
 \mathcal P_{kj}(t)=(\mathcal R_L z_k)_{t+\ell_j},\qquad
 (z_1,z_2,z_3)=(B/B_\circ,H_0,\widehat H_{\rm init}) .
\end{equation}
Here $B_\circ$ is the peak absolute support flux on the calibration grid and both fields are normalized. The shifts, in native sample intervals, are $0$ and $\pm2,\pm4,\pm6,\pm8,\pm11,\pm17,\pm24$. Generation of the bank uses reflection at the ends. It requires no dense support field, since all three signals are computable on the native grid. Their values at the labeled support positions enter Eq.~\eqref{eq:stack}. The shifted columns form a finite response dictionary, a familiar construction in dynamic identification \cite{sysid}. The sign and magnitude of a shift describe a position in this dictionary. Neither is an estimate of a material time constant.

To keep the final coefficient count fixed, the weighted neural design of the preliminary fit is decomposed by its right singular vectors. The 135 leading neural combinations and all 15 physical directions form $A$. The last 15 slots are used for the 15 synthesized responses. Retaining large singular values favors changes that the support can constrain. This choice is common to all methods using the response bank. The original preliminary readout provides a reference for the entire change in the pipeline, including the change of dictionary.

For the output in Eq.~\eqref{eq:predict}, let $U_L$ be a centered box average of width $4L+1$ with reflected endpoints. The fixed operation $\mathcal F=I-0.95U_L^2$ attenuates slow changes in the fitted correction. It is also used in generating the preliminary response on the original grid. The magnetic reference itself retains its slow component. This convention was frozen before comparing the new weighting rules.

\subsection{Source training and evaluation sequence}\label{sec:sequence}

Source materials are 3C90, N87 and 78. Training spans $25$, $50$ and $70\,^\circ$C and the two excitation frequencies. The source set for training the allocation networks contains 16 episodes per material, temperature and frequency. Each episode has six support and six query curves. Training at the lower budget uses the first two support curves. Query curves can play a different role in another training episode. The training pool contains 2,441 distinct trajectories. The separate validation pool has 864. These counts are additional to the earlier source training of the encoder. Within an episode no response contributes to both the support fit and its query loss.

The observation and direction networks have dimensions $41\to20\to3$ and $21\to20\to3$, with sigmoid-weighted linear units \cite{silu}. Together with the 90 offsets they contain 1,496 parameters. Each training step samples one task per source material. The four frequency and budget combinations cycle through the same sequence for each comparison. AdamW \cite{adam} uses an initial rate of 0.008 and weight decay of 0.005. Source validation favored 360 steps over 120 for all 16 initial rules. The four additional controls used 360 steps. Each initialization is evaluated separately. Averages across three initializations summarize training variability \cite{variance} and do not combine predictions into an ensemble.

The primary target materials are 3C94, 3E6, 3F4, 77, N27 and N30. Earlier investigations on other records of these materials informed development. The present evaluation therefore separates previously used records from newly held-out curves \cite{cawley}. Within each material and temperature, a deterministic screen excludes near-duplicate inputs using an absolute correlation threshold of 0.995. The new batches exclude previously used record identifiers. Table~\ref{tab:splits} describes the sequence. Each query is distinct from every calibration curve. Its field is read for scoring only after predictions for both budgets and all methods at that condition have been produced.

\begin{table}[!htbp]\centering\small
\caption{New 500 kHz records across six target materials and three temperatures. Draws and queries per condition refer to a single material and temperature. The two-curve draw is nested in its six-curve counterpart.}\label{tab:splits}
\begin{tabularx}{\linewidth}{@{}lXrrrr@{}}\toprule
Batch & Design specified before scoring & Draws & Queries & Support total & Query total \\
\midrule
First & Adaptive mixing & 12 & 64 & 1,296 & 1,152 \\
Second & Adaptive mixing & 12 & 64 & 1,296 & 1,152 \\
Confirmation & Shared mixing & 8 & 40 & 864 & 720 \\
\bottomrule\end{tabularx}
\end{table}

The first two batches test the adaptive mixture with the algorithm and comparisons fixed in advance. They suggested that sharing the mixture might improve performance. The configuration and four additional controls were then fixed for a third, disjoint batch. The third batch therefore supplies a separate test of this design choice on new curves from the same materials. Six remains the number of materials for paired inference. Previously unused 800 kHz records from N27 and N49 provide a limited check at another frequency. N27 also occurs in the main set.

\subsection{Comparisons and statistical unit}\label{sec:compare}

All comparisons of allocation rules use the same support and queries, physical fit, preliminary prediction, candidate bank and 165 final increments. The residual weighting network uses local descriptors and in-fit errors. The cross-curve weighting network also sees discrepancies on omitted curves. Both learn task-independent mixture and scale parameters from source data. A loss network adapts the scalar mapping of Meta-Weight-Net \cite{mw} to positive, mean-one weights. A validation-gradient rule adapts the idea of Ren et al. \cite{ren} using a support curve as the validation unit. In both adaptations source or support data replace any need for a separately labeled target validation set. The published algorithms have different original objectives. The comparisons test their weighting principles in the common regression, with capacity and optimization details in Supplementary Section S5.

The controls address three different questions. First, restricting one output throughout source training tests what the other can learn under that restriction. A second set of retrained models keeps the observation network and both message paths. Their final mixtures and final scales can each be shared across tasks or predicted from the support. The four combinations are compared retrospectively. A shared output is a learned source parameter.

Second, after joint training, one or both outputs are replaced by their source averages immediately before the final fit. The messages still use the current support. The source mean of a scale $a_j$ is computed before conversion to a penalty. A shared parameter learned under a training constraint can differ from this average.

Third, the representation is varied while retaining both decisions. Direct responses $P$ replace $D$ in the links and associated statistics. Two other networks use soft groups of in-fit or cross-curve residuals. Each group still controls a response in the final regression. Suppressing explicit messages keeps local response summaries available. Supplementary Section S5 specifies the features retained by each control.

For each material, the score averages query errors within a support draw and then averages draws, temperatures and initializations. Material means receive equal weight. A positive paired difference is a reduction in error relative to a comparator, in percentage points. A comparison is called stable at a budget when the mean improves, all three initialization means improve, a strict majority of materials improve and omitting any one material leaves a positive mean. This descriptive rule was specified before scoring. Percentile intervals enumerate all $6^6$ ordered resamples of the six paired material means \cite{efron}. They describe variation across the observed materials without adjustment for multiple comparisons. Detailed tables give separate results by batch and budget.
\section{Results}\label{sec:results}

\subsection{A fit on two measured trajectories}\label{sec:example}

\begin{figure}[!htbp]\centering
\includegraphics{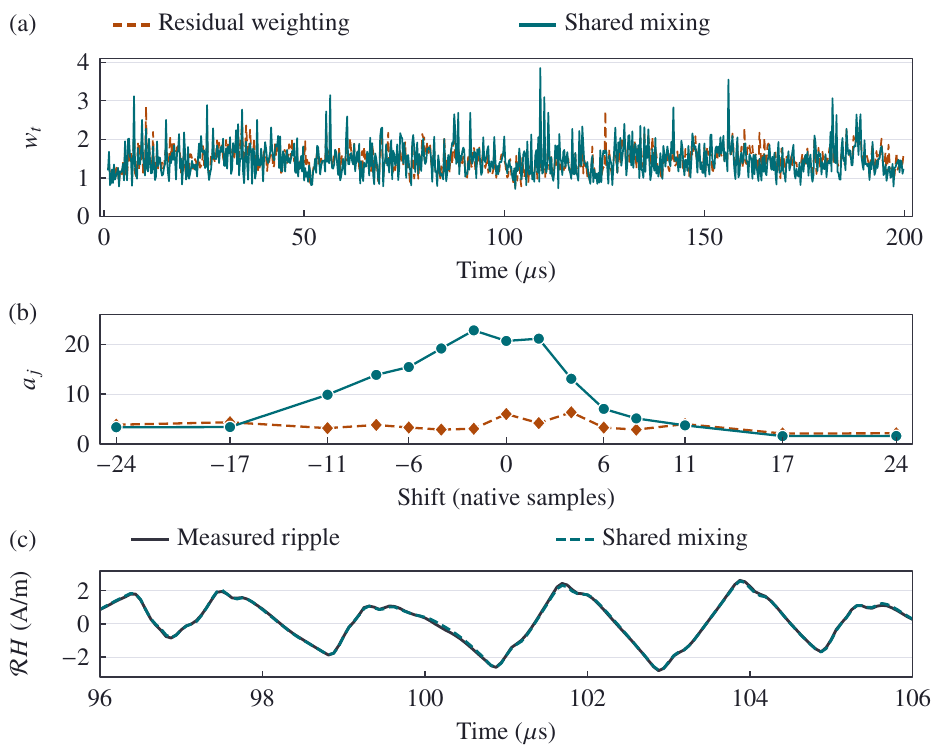}
\caption{From calibration to prediction on material 3C94 at $25\,^\circ$C and 500 kHz. The networks weight the ripple rows of the first calibration curve (a) and scale the 15 directions common to the two calibration curves (b). A central $10\,\mu$s window of the first query compares measured and predicted field ripple (c). Supplementary Fig.~S1 gives the complete trace.}\label{fig:example}
\end{figure}

Figure~\ref{fig:example} follows one calibration through to its first query. The example uses the first material, temperature, draw, initialization and query in the confirmation batch. The two models start from the same physical reference and see the same two labeled paths. Ordinary residual weighting and joint allocation both vary substantially over a path. Their largest difference is easier to see in the fitted directions. With shared mixing, the direction scale rises to 22.82 at a shift of $-2$ samples and falls to 1.56 at $+24$. In the residual network the corresponding scales are fixed by source training. A high value relaxes the penalty on the whole synthesized direction. It says little about how large the resulting correction will be until the fit is solved.

On this query the ripple errors are 5.070\% for residual weighting, 4.947\% for shared mixing and 4.927\% for adaptive mixing. These differences are hard to discern from the two overlaid traces. The relative ordering of the two mixtures on this curve also differs from their average ordering. The remaining comparisons use paired errors over all queries.

\subsection{How much does joint allocation add to a common set of responses?}\label{sec:primary}

On the first two batches the preliminary readout has mean relative ripple errors of 4.7345\% and 3.8834\% with two and six calibration curves (Table~\ref{tab:primary}). Replacing the weakest neural combinations with synthesized responses and learning a shared allocation already reduces these values to 4.5349\% and 3.7128\%, even with uniform observation weights. The full change from the preliminary readout to adaptive mixing amounts to relative reductions of 7.33\% and 7.05\%. Part of this gain is available to any rule that uses the same response bank.

\begin{table}[!htbp]\centering\small\setlength{\tabcolsep}{3.4pt}
\caption{Relative ripple error (\%) on the two new batches. Each pair of columns gives two and six calibration curves. The last pair averages the two batches within material. Bold identifies the prespecified model. Published weighting rules are task adaptations.}\label{tab:primary}
\begin{tabular*}{\linewidth}{@{\extracolsep{\fill}}lrrrrrr@{}}\toprule
&\multicolumn{2}{c}{First batch}&\multicolumn{2}{c}{Second batch}&\multicolumn{2}{c}{Mean}\\
\cmidrule(lr){2-3}\cmidrule(lr){4-5}\cmidrule(l){6-7}
Method & 2 & 6 & 2 & 6 & 2 & 6 \\\midrule
Preliminary readout & 4.7092 & 3.8458 & 4.7598 & 3.9210 & 4.7345 & 3.8834 \\
Uniform row weights & 4.5074 & 3.6751 & 4.5623 & 3.7505 & 4.5349 & 3.7128 \\
Residual weighting & 4.4402 & 3.6221 & 4.4895 & 3.6973 & 4.4649 & 3.6597 \\
Cross-curve weighting & 4.4066 & 3.6102 & 4.4453 & 3.6842 & 4.4260 & 3.6472 \\
Meta-Weight-Net & 4.4794 & 3.6518 & 4.5348 & 3.7271 & 4.5071 & 3.6894 \\
Log-loss weighting & 4.4576 & 3.6368 & 4.5182 & 3.7114 & 4.4879 & 3.6741 \\
Validation gradient & 4.5026 & 3.6676 & 4.5552 & 3.7403 & 4.5289 & 3.7040 \\
\midrule
\textbf{Adaptive mixing} & \textbf{4.3694} & \textbf{3.5702} & \textbf{4.4055} & \textbf{3.6490} & \textbf{4.3874} & \textbf{3.6096} \\
\bottomrule\end{tabular*}
\end{table}

The more informative comparison gives the ordinary residual network exactly these candidates. Its scores are 4.4649\% and 3.6597\%. Adaptive mixing reaches 4.3874\% and 3.6096\%, relative improvements of 1.73\% and 1.37\%. In percentage points the mean reductions are 0.07745 and 0.05005, with paired 95\% intervals of $[0.04131,0.11567]$ and $[0.02909,0.07064]$. Each of the six materials improves in each batch at both budgets. This is the size of the gain over a learned rule with access to the same responses.

Cross-curve weighting closes about half the gap at two curves. It reduces the error of ordinary weighting by 0.03891 percentage points, leaving 0.03854 points between it and adaptive mixing. With six curves the remaining difference is 0.03758 points. The initializations agree on the sign at both budgets in each batch. Both adaptations of loss-based weighting and both validation-gradient settings also meet the stability criterion in favor of joint allocation. The comparison with the cross-curve network is particularly useful because its input already indicates when one support path predicts another poorly.

\begin{figure}[!htbp]\centering
\includegraphics{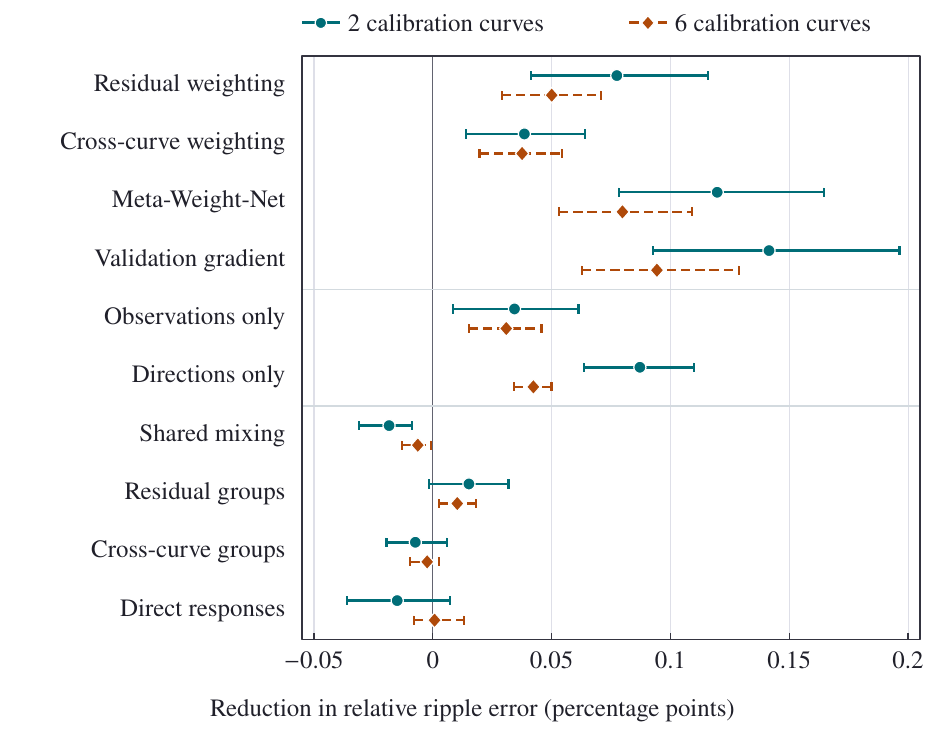}
\caption{Paired reduction in relative ripple error on the first two batches. Each point is the mean comparator error minus the adaptive-mixing error across six materials. Lines give descriptive 95\% paired bootstrap intervals. Positive values favor adaptive mixing. The lower rows allow the comparison network to allocate both sides of the fit.}\label{fig:paired}
\end{figure}

\subsection{What is gained by training the two decisions together?}\label{sec:ablate}

The cross-curve comparison leaves open whether richer features alone would close the remaining gap. Table~\ref{tab:allocation} keeps the response statistics and restricts the network outputs. Learning only the observation rule gives errors of 4.42181\% and 3.64056\%. With uniform observation weights and adaptive directions the errors are 4.47458\% and 3.65196\%. Joint training improves on both controls in each batch. Even when both messages reach their destinations, requiring the final mixture and scales to be shared across tasks during training leaves a gap of 0.03567 and 0.02953 percentage points. The return message alone is insufficient to recover the benefit of letting the direction network control the fit.

\begin{table}[!htbp]\centering\small
\caption{Retrained controls on the first two batches. The difference $\Delta$ is the comparator error minus the adaptive-mixing error in percentage points. The scale and mixture constraints affect the final synthesized columns.}\label{tab:allocation}
\begin{tabular*}{\linewidth}{@{\extracolsep{\fill}}lrrrr@{}}\toprule
Method & Error, 2 (\%) & Error, 6 (\%) & $\Delta_2$ & $\Delta_6$\\\midrule
Observations only & 4.42181 & 3.64056 & 0.03438 & 0.03092 \\
Directions only & 4.47458 & 3.65196 & 0.08715 & 0.04233 \\
Fixed directions with messages & 4.42310 & 3.63916 & 0.03567 & 0.02953 \\
No messages & 4.38868 & 3.61107 & 0.00125 & 0.00143 \\
\midrule
Direct responses & 4.37244 & 3.61038 & $-0.01499$ & 0.00075 \\
In-fit residual groups & 4.40263 & 3.61994 & 0.01520 & 0.01031 \\
Cross-curve groups & 4.38009 & 3.60727 & $-0.00734$ & $-0.00236$ \\
\midrule
Shared scales & 4.43233 & 3.64469 & 0.04490 & 0.03505 \\
Shared mixing & 4.36904 & 3.60333 & $-0.01840$ & $-0.00630$ \\
\textbf{Adaptive mixing} & \textbf{4.38743} & \textbf{3.60963} & \textbf{--} & \textbf{--} \\
\bottomrule\end{tabular*}
\end{table}

\subsection{A reason to share the mixture}\label{sec:which}

A direction can change in two ways. Its composition can move toward a different response channel, or its penalty can change with the composition held fixed. The last block of Table~\ref{tab:allocation} separates these choices. With shared scales and adaptive mixtures the errors reach 4.43233\% and 3.64469\%. With shared mixtures and adaptive scales they fall to 4.36904\% and 3.60333\%. The second option suggested a specific design to test on fresh curves.

The geometry of the support fits offers a possible explanation. Normalize each adaptively mixed column to unit RMS and regress it on the 150 retained columns and the 15 directions formed with the source mean proportions. The relative RMS left outside that span averages 1.02\% at two curves and 1.14\% at six. Thus appreciable changes in proportions need not yield large changes in the span observed on the support. The diagnostic concerns support geometry. A new excitation could still distinguish these directions, as Eq.~\eqref{eq:querynet} indicates. A separate batch tests the decision to share the proportions.
\subsection{A prospective test of shared mixing}\label{sec:confirm}

The decision to share the proportions preceded access to the third batch of query fields. The new test comprises 720 excitations of the same six materials, each predicted from eight different calibration sets. Table~\ref{tab:confirm} gives the results. With two calibration curves, the jointly trained model with shared proportions reduces the mean error from 4.26432\% under ordinary residual weighting to 4.18857\%. With six, the corresponding change is from 3.62003\% to 3.56465\%. These are relative reductions of 1.78\% and 1.53\%. The intervals for the reductions in percentage points are $[0.03506,0.11748]$ and $[0.03256,0.08064]$. All six materials improve at both budgets.

\begin{table}[!htbp]\centering\small\setlength{\tabcolsep}{3pt}
\caption{Confirmation on new 500 kHz curves. The two entries under each heading refer to the calibration budgets. Positive $\Delta$ and material wins favor shared mixing. The grouped and direct controls in the last block share the same constraint on mixing.}\label{tab:confirm}
\begin{tabular*}{\linewidth}{@{\extracolsep{\fill}}lrrrrrr@{}}\toprule
&\multicolumn{2}{c}{Error (\%)}&\multicolumn{2}{c}{$\Delta$ (points)}&\multicolumn{2}{c}{Wins}\\
\cmidrule(lr){2-3}\cmidrule(lr){4-5}\cmidrule(l){6-7}
Method & 2 & 6 & 2 & 6 & 2 & 6 \\\midrule
Residual weighting & 4.26432 & 3.62003 & 0.07574 & 0.05538 & 6/6 & 6/6 \\
Cross-curve weighting & 4.23084 & 3.60753 & 0.04227 & 0.04288 & 6/6 & 6/6 \\
Meta-Weight-Net & 4.30516 & 3.64812 & 0.11659 & 0.08347 & 6/6 & 6/6 \\
Validation gradient & 4.32351 & 3.66183 & 0.13494 & 0.09718 & 6/6 & 6/6 \\
Loss and direction scales & 4.25436 & 3.60121 & 0.06579 & 0.03657 & 6/6 & 6/6 \\
\midrule
Observations only & 4.22604 & 3.60092 & 0.03747 & 0.03628 & 5/6 & 6/6 \\
Directions only & 4.27878 & 3.61268 & 0.09021 & 0.04803 & 6/6 & 6/6 \\
Fixed directions with messages & 4.22907 & 3.59826 & 0.04050 & 0.03361 & 6/6 & 6/6 \\
\midrule
In-fit residual groups & 4.21513 & 3.58555 & 0.02656 & 0.02091 & 5/6 & 6/6 \\
Cross-curve groups & 4.18647 & 3.57322 & $-0.00210$ & 0.00858 & 3/6 & 5/6 \\
Direct responses & 4.18701 & 3.56807 & $-0.00156$ & 0.00343 & 2/6 & 5/6 \\
Adaptive mixing & 4.20281 & 3.57198 & 0.01424 & 0.00734 & 5/6 & 4/6 \\
\textbf{Shared mixing} & \textbf{4.18857} & \textbf{3.56465} & \textbf{--} & \textbf{--} & \textbf{--} & \textbf{--} \\
\bottomrule\end{tabular*}
\end{table}

\begin{figure}[!htbp]\centering
\includegraphics{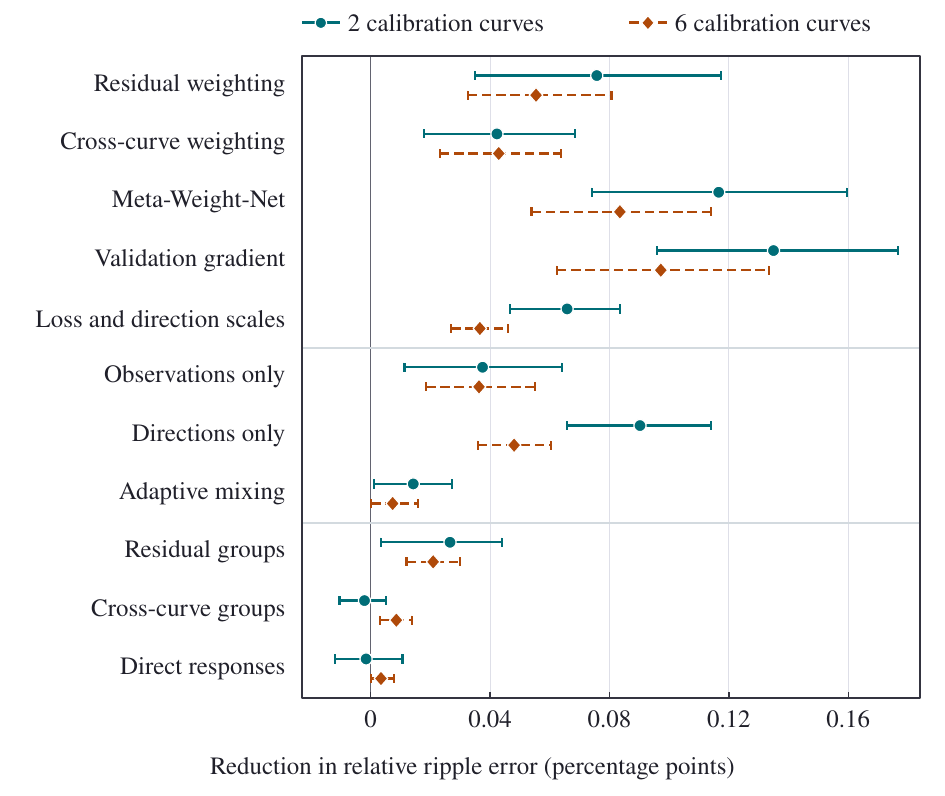}
\caption{Paired comparisons for shared mixing on the confirmation batch. Positive differences favor the specified model. The intervals resample materials. All entries use the same 720 query curves.}\label{fig:confirmation}
\end{figure}

Both one-sided controls again gave higher errors. A further control allows a loss-weighting network to learn the scales of physical directions as well. Its 1,797 parameters exceed the 1,496 in the proposed allocation network. Shared mixing retains an advantage of 0.06579 and 0.03657 points (\Fref{fig:confirmation}). The information used for the two decisions matters, as the comparisons with richer representations below illustrate.

Both forms of mixing meet the stability criterion against ordinary, cross-curve, loss-based and validation-gradient weighting. Between the two forms, the mean difference favors sharing by 0.01424 and 0.00734 points. Only two of the three initializations favor it at two curves. The third batch supports the simpler composition rule as a viable choice. It provides weaker evidence for ranking the two forms against each other.

\subsection{What the direction network learns to vary}\label{sec:constraints}

The third batch makes it possible to revisit the distinction between composition and penalty under both mixing rules. Table~\ref{tab:factor} reorganizes the trained controls by their constraints. This comparison is retrospective. Within each pair of rows, only the final scale constraint changes. All networks retain the observation decision and both message paths.

\begin{table}[!htbp]\centering\small\setlength{\tabcolsep}{3pt}
\caption{Final outputs allowed to vary across tasks during training. All four models learn observation weights and exchange messages. Entries are mean relative ripple errors (\%). The designated models were the last row for the first two batches and the second row for the third.}\label{tab:factor}
\begin{tabular*}{\linewidth}{@{\extracolsep{\fill}}llrrrr@{}}\toprule
\multicolumn{2}{c}{Training constraint}&\multicolumn{2}{c}{First two batches}&\multicolumn{2}{c}{Third batch}\\
\cmidrule(r){1-2}\cmidrule(lr){3-4}\cmidrule(l){5-6}
Mixture & Scale & 2 & 6 & 2 & 6 \\\midrule
Shared & Shared & 4.42310 & 3.63916 & 4.22907 & 3.59826 \\
Shared & Adaptive & 4.36904 & 3.60333 & 4.18857 & 3.56465 \\
Adaptive & Shared & 4.43233 & 3.64469 & 4.23654 & 3.60461 \\
Adaptive & Adaptive & 4.38743 & 3.60963 & 4.20281 & 3.57198 \\
\bottomrule\end{tabular*}
\end{table}

With shared mixtures, allowing the scales to depend on the calibration curves reduced error by 0.05406 and 0.03583 percentage points on the first two batches. With adaptive mixtures the reductions were 0.04490 and 0.03505 points. The third batch showed the same pattern, with reductions of 0.04050 and 0.03361 points under shared mixing and 0.03373 and 0.03262 under adaptive mixing.

Reading down the table at a given scale constraint gives a different result. Adaptive mixtures yielded slightly higher means throughout. Splitting the first two batches gives 12 scale comparisons across three batches, two budgets and two mixture constraints. All met the descriptive stability criterion, with reductions from 0.03262 to 0.05466 points (Supplementary Section S9). They share six materials and overlapping calibration subsets. The repetition documents consistency across related settings without increasing the number of independent materials.

\subsection{Shared scales during training and after training}\label{sec:replace}

Does the final fit still need scales specific to the current curves? Table~\ref{tab:replace} separates a training constraint from three replacements in a frozen network. Each initialization supplies source means by budget and frequency. Replacing the final scales preserves the messages about the current curves that inform the observation weights.

\begin{table}[!htbp]\centering\small\setlength{\tabcolsep}{3pt}
\caption{Training constraints and output replacements on the third batch. All models share the final mixture. The first row constrains scales across budgets and frequencies. The other rows use one trained network. Positive $\Delta$ denotes higher error than the last row, in percentage points.}\label{tab:replace}
\begin{tabular*}{\linewidth}{@{\extracolsep{\fill}}lrrrr@{}}\toprule
Intervention & Error, 2 (\%) & Error, 6 (\%) & $\Delta_2$ & $\Delta_6$\\\midrule
Train with shared scales & 4.22907 & 3.59826 & 0.04050 & 0.03361 \\
\midrule
Replace scales & 4.18138 & 3.56239 & $-0.00719$ & $-0.00226$ \\
Replace weights & 4.23397 & 3.57431 & 0.04539 & 0.00967 \\
Replace both & 4.23215 & 3.57278 & 0.04357 & 0.00813 \\
\textbf{No replacement} & \textbf{4.18857} & \textbf{3.56465} & \textbf{--} & \textbf{--} \\
\bottomrule\end{tabular*}
\end{table}

\begin{figure}[!htbp]\centering
\includegraphics{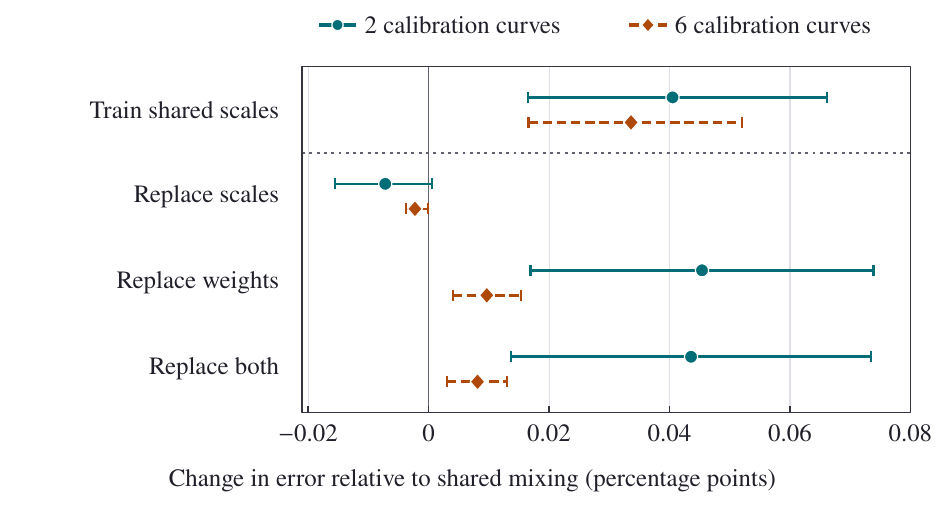}
\caption{Change in third-batch error relative to joint training with shared mixing. The top row constrains training. Below the dotted line only final outputs change. Points are paired material means and bars are descriptive 95\% bootstrap intervals. Positive values indicate a cost.}\label{fig:replace}
\end{figure}

Training with globally shared scales raised error by 0.04050 and 0.03361 percentage points. After joint training, substitution of the corresponding source means changed error by $-0.00719$ and $-0.00226$ points (\Fref{fig:replace}). The paired interval at two curves includes zero. The mean scale across directions was 4.076 at both budgets under the training constraint. The source means used for replacement averaged 11.565 and 15.629, respectively (Supplementary Table S19).

Observation weights behaved differently. With adaptive scales, replacing the weights raised error by 0.04539 and 0.00967 points. With the scales already set to their source means, the same replacement cost 0.05077 and 0.01039 points. The observation rule retained its value under both scale choices, with the larger cost of removing its variation at two curves.

\subsection{How much do the response links contribute?}\label{sec:connections}

The two outputs remain coupled by Eq.~\eqref{eq:joint} even when the networks stop exchanging messages. With adaptive mixtures on the first two batches, retraining without either message raised error by only 0.00125 and 0.00143 points (Table~\ref{tab:allocation}). The corresponding changes on the third batch were $-0.00504$ and $0.00286$ points. Both local networks still received summaries of the conditional responses. Direct responses retained the conditional discrepancy and the candidate normalization. Under shared mixing on the third batch, the direct control was 0.00156 points better at two curves and 0.00343 worse at six.

A strong alternative groups observations by cross-curve residuals. On the first two batches it obtained 4.38009\% and 3.60727\%. With the same shared-mixture constraint as the designated third-batch model, its error was 0.00210 points lower at two curves and 0.00858 higher at six. Relative to cross-curve weighting alone, this grouped model reduced error by 0.04437 and 0.03431 points. That comparison changes both aggregation and the outputs available to the network. It provides a second example of effective joint allocation, with little separation between the two ways of relating observations to directions.

A trained network can nevertheless rely on the correspondence it has learned. Cyclically shifting the candidate features and links relative to the physical columns raised error by 0.10192 and 0.03910 points on the first two batches. Shifting the local response features and links in time cost only 0.00449 and 0.00118 points. The shift creates unfamiliar combinations of features. It tests sensitivity to a broken correspondence. Retraining tests how well an alternative correspondence can be learned.

\subsection{Comparisons at a common effective dimension}\label{sec:penalty}

Mean-one observation weights and the same number of columns do not imply equal shrinkage. For a fixed support design and allocation, the conditional effective dimension of the last ridge fit is \cite{ridge,gcv}
\begin{equation}\label{eq:df}
 \nu(\tau)=\operatorname{tr}\!\left[
 (X^\top WX+\tau I)^{-1}X^\top WX\right]
 =\sum_l\frac{\xi_l}{\xi_l+\tau},
\end{equation}
where $\xi_l$ are the eigenvalues of the weighted Gram matrix. The main fit has $\tau=1$ in the scaled coordinates. For every support draw, a scalar search instead matches $\nu$ to the corresponding preliminary readout, holding $W$ and the columns fixed. The mean targets on the first two batches are 58.79 and 62.29. This trace counts the sensitivity of the final fitted values to their target conditional on the design. It excludes the sensitivity of the design itself to the labels.

\begin{table}[!htbp]\centering\small\setlength{\tabcolsep}{3pt}
\caption{Effective dimension before matching on the first two batches and ripple errors (\%) after matching on each batch group. Cross-curve groups here use adaptive proportions in both groups.}\label{tab:df}
\begin{tabular*}{\linewidth}{@{\extracolsep{\fill}}lrrrrrr@{}}\toprule
&\multicolumn{2}{c}{Original $\nu$}&\multicolumn{2}{c}{First two}&\multicolumn{2}{c}{Confirmation}\\
\cmidrule(lr){2-3}\cmidrule(lr){4-5}\cmidrule(l){6-7}
Method & 2 & 6 & 2 & 6 & 2 & 6 \\\midrule
Residual weighting & 74.35 & 78.79 & 4.5679 & 3.7556 & 4.3680 & 3.7173 \\
Cross-curve weighting & 75.12 & 79.68 & 4.5408 & 3.7442 & 4.3455 & 3.7060 \\
Meta-Weight-Net & 67.77 & 71.65 & 4.5697 & 3.7459 & 4.3667 & 3.7045 \\
Validation gradient & 66.08 & 69.79 & 4.5872 & 3.7508 & 4.3821 & 3.7093 \\
Cross-curve groups & 76.71 & 81.75 & 4.5001 & 3.7116 & 4.3121 & 3.6727 \\
Adaptive mixing & 76.39 & 82.17 & 4.5180 & 3.7198 & 4.3323 & 3.6823 \\
Shared mixing & 76.26 & 82.35 & 4.4965 & 3.7152 & 4.3175 & 3.6764 \\
\bottomrule\end{tabular*}
\end{table}

After matching, the gain over ordinary residual weighting is 0.04983 and 0.03583 points on the first two batches and 0.05056 and 0.04084 on the third (Table~\ref{tab:df}). More directly, with shared mixtures on the third batch, allowing the scales to vary during training retains gains of 0.03037 and 0.02359 points over shared scales. Matching total sensitivity leaves the distribution of penalties across directions free to vary. Against cross-curve groups with shared mixtures the corresponding gains are $-0.01142$ and $0.00071$ points. The trace comparison therefore preserves the distinction between what is learned and how the two networks communicate.
\subsection{Record length, frequency and prediction target}\label{sec:scope}

The first two batches and the confirmation all sample long 500 kHz transients. Table~\ref{tab:scope} applies the original adaptive model to additional records without changing its rule. On the six-material 800 kHz replay, the reductions over ordinary residual weighting are 0.0340 and 0.0212 points. The new 800 kHz subset also favors joint allocation, though it contains only two materials. The short 800 kHz records give a useful limit. With two support curves the error rises from 13.2422\% to 13.4207\%. With six it falls, but the comparison is sensitive to the material. Shorter records provide fewer examples of how a candidate responds to an excitation. They also change the set of materials, so record length alone cannot explain this reversal.

\begin{table}[!htbp]\centering\small\setlength{\tabcolsep}{3pt}
\caption{Additional cohorts. Relative ripple error (\%) compares ordinary residual weighting with adaptive mixing. Replays use records seen in earlier studies. $m$ counts materials.}\label{tab:scope}
\begin{tabular*}{\linewidth}{@{\extracolsep{\fill}}lrrrrr@{}}\toprule
&&\multicolumn{2}{c}{Two curves}&\multicolumn{2}{c}{Six curves}\\
\cmidrule(lr){3-4}\cmidrule(l){5-6}
Records & $m$ & Residual & Adaptive & Residual & Adaptive \\\midrule
500 kHz, first replay & 6 & 4.2112 & 4.1606 & 3.5765 & 3.5301 \\
500 kHz, second replay & 6 & 4.3643 & 4.3054 & 3.6007 & 3.5492 \\
800 kHz, six materials & 6 & 4.9735 & 4.9395 & 4.1895 & 4.1683 \\
800 kHz, three materials & 3 & 4.6946 & 4.6402 & 3.6063 & 3.5893 \\
800 kHz, new records & 2 & 4.0042 & 3.9196 & 3.2330 & 3.2108 \\
500 kHz, short & 5 & 10.3238 & 10.2243 & 8.9095 & 8.7682 \\
800 kHz, short & 4 & 13.2422 & 13.4207 & 11.1419 & 10.9544 \\
\bottomrule\end{tabular*}
\end{table}

The target operation also matters. On the first two batches the relative error on the entire field changes from 9.8423\% to 9.8338\% with two curves and from 7.6524\% to 7.6361\% with six. At six curves the peak error increases from 2.2464\% to 2.2536\%. The source objective explicitly rewards transfer of ripple. Improving a period contrast can leave the slow field and its extrema almost unchanged. Supplementary tables report the three targets side by side.

\subsection{Cost of calibration and reuse}\label{sec:cost}

The conditional responses require one factorization of a $150\times150$ matrix and triangular solves for all 45 columns. The largest link array has $9600\times45$ entries in the six-curve setting. The implementation never forms the $9600\times9600$ matrix $M$. After allocation, a single 165-dimensional solve serves every new input at that condition. A prediction requires the preliminary response on that input in order to build its 45 candidates.

\begin{table}[!htbp]\centering\small\setlength{\tabcolsep}{3pt}
\caption{Median wall time (ms) on the case in \Fref{fig:example}. The initial stage includes omitted-curve fits. Allocation includes the final solve. Calibration includes the reference fit. Query is the cost of an additional prediction.}\label{tab:time}
\begin{tabular*}{\linewidth}{@{\extracolsep{\fill}}lrrrrrr@{}}\toprule
Method & $n$ & Initial & Responses & Allocation & Calibration & Query \\\midrule
Residual weighting & 2 & 54.16 & 14.03 & 3.80 & 74.65 & 4.30 \\
Adaptive mixing & 2 & 54.01 & 13.91 & 3.63 & 74.13 & 4.25 \\
Shared mixing & 2 & 53.45 & 13.88 & 3.90 & 74.04 & 4.28 \\
Residual weighting & 6 & 104.72 & 16.99 & 4.95 & 137.29 & 4.25 \\
Adaptive mixing & 6 & 104.92 & 17.00 & 4.78 & 136.97 & 4.20 \\
Shared mixing & 6 & 105.32 & 16.95 & 5.05 & 138.38 & 4.23 \\
\bottomrule\end{tabular*}
\end{table}

On a GeForce RTX 3080 the median calibration time for shared mixing was 74.04 ms with two curves and 138.38 ms with six (Table~\ref{tab:time}). The additional query took about 4.2 ms. These timings start with input descriptors in memory. All three comparisons use a common implementation that prepares even the statistics unused by the ordinary weighting rule. The table identifies the cost of the common preparation and the opportunity to reuse it. An optimized residual-only implementation could skip some of this work.
\subsection{When should a physical correction enter a model?}\label{sec:plate}

Magnetic calibration replaces a final output. What if a known correction alters the input to the next step? Contact geometry in a simulated composite plate offers a test.

Each fit uses eight temperature fields, two heat sources on each of four material layouts. The target is the mean temperature of every block in a $16\times16$ plate under new layouts and new sources. Following work on learned discretizations and differentiable solvers \cite{bar,um}, a local network corrects a coarse conduction model in three steps. For training, a fixed operator $\mathcal H$ takes conductance-weighted differences across faces and retains a scaled temperature term. Applying it to both the reference field $y$ and the prediction $\hat y$ exposes errors in heat transport. For a parameter $\theta$, the unnormalized loss for one field has derivative
\begin{equation}\label{eq:platealign}
 \partial_\theta \norm{\mathcal H(\hat y-y)}_2^2
 =2\langle \mathcal H(\hat y-y),\,\mathcal H\,\partial_\theta\hat y\rangle .
\end{equation}
In Eq.~\eqref{eq:decomp} each residual contributes in proportion to a candidate's net response. In Eq.~\eqref{eq:platealign} that role falls to the temperature change a parameter can produce under the same operation. The plate solver learns local gains under a fixed metric without the neural calibration layer.

\begin{figure}[!htbp]\centering
\includegraphics{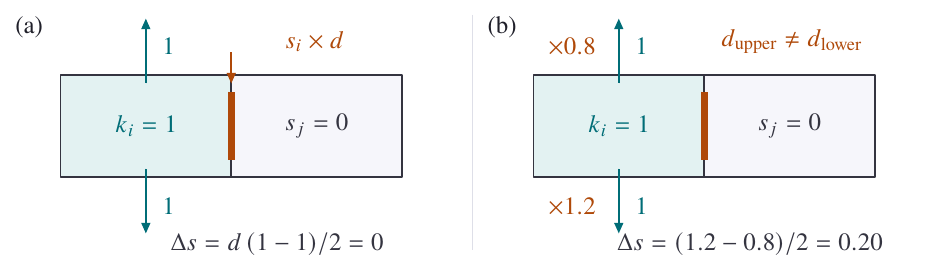}
\caption{Two equal outward currents in block $i$ beside a contact with block $j$. (a) A gain on the reconstructed slope leaves zero unchanged. (b) Gains on the separate currents can change the mismatch $\Delta s$ across the contact. The values illustrate one local calculation before stability scaling.}\label{fig:plate}
\end{figure}

For a vertical interface, block $i$ contributes the slope $(j_{\rm lower}-j_{\rm upper})/(2k_i)$, where $k_i$ is its conductivity. Equal outward currents cancel. A gain on this slope can no longer distinguish their contributions. Applying separate gains before subtraction preserves that option (\Fref{fig:plate}). Each network has 1,445 parameters.

\begin{table}[!htbp]\centering\small
\caption{Mean relative temperature error (\%) on the composite plate. Each batch pairs four training groups across all rows on the same 64 new layouts and 32 new sources. Both losses use the same temperature metric for evaluation.}\label{tab:plate}
\begin{tabular*}{\linewidth}{@{\extracolsep{\fill}}llrr@{}}\toprule
Training discrepancy & Quantity adjusted & Batch 1 & Batch 2 \\\midrule
Temperature & Slope & 0.05601 & 0.05195 \\
Temperature & Currents & 0.04555 & 0.04515 \\
Energy & Slope & 0.04837 & 0.04586 \\
Energy & Currents & 0.03687 & 0.03792 \\
\bottomrule\end{tabular*}
\end{table}

Table~\ref{tab:plate} separates the loss from the placement of the gain. With separate current gains, replacing the temperature loss by the energy loss reduced error by 19.05\% and 16.02\% in the two batches. With the energy loss fixed, moving the gains from slopes to currents reduced error by 23.77\% and 17.31\%. Each comparison favored the change in all eight paired groups. The larger comparison of gain placement under the energy loss gave reductions of 20.04\% and 18.98\% over 30 groups per batch. The smaller study reuses the first four groups of each batch (Supplementary Section S14).

The timing test changes the geometry of a thermal contact \cite{cooper,laraqi}. Moving a conducting strip from the center of a face to its ends changes the second moment of the conductance profile while preserving its mean. The solver uses that moment to couple neighboring slopes. All three training and prediction schedules use labels for the actual contact. Only the moment supplied to the solver changes.

\begin{table}[!htbp]\centering\small
\caption{Mean relative temperature error (\%) over 12 paired training groups, 40 new layouts and 16 new sources. Within each contact profile the first two rows share weights and the last two share the geometry at prediction.}\label{tab:moment}
\begin{tabular*}{\linewidth}{@{\extracolsep{\fill}}llrrr@{}}\toprule
\multicolumn{2}{c}{Moment used by the solver} & \multicolumn{3}{c}{Contact profile}\\
\cmidrule(r){1-2}\cmidrule(l){3-5}
Training & Prediction & Center & Ends & Uniform \\\midrule
Central & Central & 0.03819 & 0.17760 & 0.10555 \\
Central & Matched & 0.03819 & 0.70565 & 0.44493 \\
Matched & Matched & 0.03819 & 0.10391 & 0.06682 \\
\bottomrule\end{tabular*}
\end{table}

With end contacts, substituting the matched moment in a frozen network raised error from 0.17760\% to 0.70565\% (Table~\ref{tab:moment}). Training with that same moment brought the error to 0.10391\%. Uniform contact gave the same ordering. The last two rows use identical equations and geometry at prediction. The networks differ in the currents they learned to correct.
\section{Discussion}\label{sec:discussion}

\subsection{Learning a rule and applying it to new curves}

The third batch separates two questions about directional scales. Which training rule predicts new curves more accurately? After learning that rule, which outputs still need to depend on the current curves? Training with adaptive scales helped at both budgets. With the resulting network held fixed, the final regression retained its accuracy when the scales were averaged within each budget and frequency.

Two explanations remain plausible. Equation~\eqref{eq:sensitivity} shows how a change in scale can alter the gradient received by the observation network. A second possibility is that the budgets themselves call for different amounts of shrinkage. The global training constraint pools budgets and frequencies, whereas the replacement preserves those distinctions. The comparisons therefore leave open how much of the training gain requires information from individual curves. For a new task, the replacement test identifies which final outputs can be shared while the internal messages remain active.

The plate illustrates why the position of the substitution matters. Magnetic calibration averages a final output after the observation network has received information from the current curves. In the plate, the contact coefficient changes the currents passed to the next correction. Even with the same contact geometry at prediction, the two fits in the last rows of Table~\ref{tab:moment} have learned to correct different states.

The effective-dimension check points to a related design choice. A network that rescales columns learns a distribution of penalties. A network that places large weights on a few observations changes which combinations of columns those data constrain. The two changes act on the same Gram matrix. Matching its scalar measure of complexity removes one explanation for the gains but leaves this directional interaction intact. Estimated scales should consequently be interpreted as properties of the fitting rule. An interpretation as identified material properties would require separate measurements and a model of discrepancy \cite{bryn}.

\subsection{What the common operation contributes}

The motivating example separates two roles of an operation. Taking a derivative reveals an oscillation. Taking the derivative of a possible correction shows whether a change along that correction would follow the oscillation. The second role is especially useful when only part of a physical relation is known. It requires a computable response to a proposed change, even if the process that created the measured discrepancy is unknown. In the magnetic experiment the period contrast supplies the first comparison. Refitting the retained functions supplies the second, more demanding comparison against changes the existing model can already make.

Consider a position at which the relative error is large on both support curves. A loss network can react to its size. A cross-curve network can also tell whether the error persists when the other curve is used for fitting. The conditional response adds a third piece of information. It specifies which candidate changes would survive competition with the retained features at that position. Reading down a column then shows whether those positions support a consistent change across curves. This relation is available to the network before fitting the candidate coefficients. It gives a concrete way to use knowledge about possible changes even if their magnitudes and signs have to be learned from data.

What can be inferred from this construction differs from what can be inferred from its prediction error. Equation~\eqref{eq:influence} identifies the exact net response to one candidate in the auxiliary regression. The competing networks establish that other representations can guide a comparably accurate joint fit. A setting where these choices might diverge is one in which the competing features explain a candidate well on the measured inputs but poorly on a new input. The support and query terms in Eq.~\eqref{eq:querynet} specify the discrepancy to examine in that setting.

\subsection{Conditions for applying the design elsewhere}

Three requirements follow from the construction. A measured target and a computable approximation must admit an operation with the same interpretation. Each candidate must have an evaluation on an unlabeled query input. Finally, source tasks must contain independent paths on which a proposed update can fail. A filtered observation that vanishes at every labeled location, or a correction defined using an unobserved query state, violates these requirements. For a different sensor or a different output, the sampling rate and measurement noise determine the range of operations worth considering. The appropriate scale can differ from the one that makes a discrepancy most visible.

The magnetic experiments concern offline regression with a known input trajectory. A bidirectional bank, centered filtering and an available future excitation distinguish this task from online magnetic simulation and short-window forecasting \cite{maglearn,prsagru,circuit}. Results from challenge protocols with different histories or targets \cite{mc2} cannot serve as a numerical ranking here. A causal application would require one-sided features and a new evaluation. The confirmation provides evidence about new trajectories within six target materials. How reliably the learned allocation transfers to other material families or to a second physical system remains an open empirical question.

\section{Conclusion}

For a fixed calibration budget, the value of an observation depends on the corrections available to the fit. Applying the same operation to measured and predicted responses and to possible corrections makes this dependence explicit. The proposed layer uses the net responses after refitting to connect two networks that learn observation weights and directional penalties through a single regression.

Across three batches of measured magnetic transients, prediction improved when both decisions could adapt during training. Even with shared mixtures, allowing the scales to vary helped consistently. Once trained, the network retained its accuracy with final scales shared within each budget and frequency while the observation weights still responded to each calibration set. Grouped residuals gave similar accuracy when used to guide both decisions. In a simulated plate, the same contact correction helped or harmed prediction depending on when it entered the solver. For a new few-shot application, these findings suggest learning the two decisions together, then testing each output for the need to vary at prediction time.
\begin{singlespace}
\section*{Data and code availability}
The Princeton MagNet measurements are available under CC BY 4.0 \cite{magdata}. Reproducing magnetic training requires the original waveforms. The supplement specifies the plate simulations and evaluation splits. The research archive holds the trained parameters, evaluation scripts and paired scores for both studies.
\section*{Declaration of generative AI and AI-assisted technologies in the manuscript preparation process}
OpenAI Codex was used for code preparation and language polishing. The authors take responsibility for the content of this article.
\begingroup\small\setlength{\bibsep}{1.65pt plus .4pt minus .25pt}

\endgroup
\end{singlespace}
\end{document}


\begin{center}
{\large\bfseries Supplementary material\par}
\vspace{7pt}
{\Large\bfseries Joint learning of observation weights and directional penalties in physics-guided few-shot regression\par}
\KBSsuppauthors{Corresponding author}
\end{center}
\setstretch{1.19}
\setcounter{tocdepth}{1}

\begin{singlespace}
\makeatletter
\let\savednumberline\numberline
\renewcommand{\numberline}[1]{\makebox[2.65em][l]{#1}\hspace{-.15em}}
\tableofcontents
\let\numberline\savednumberline
\makeatother
\end{singlespace}
\medskip
Sections S1--S5 specify the computation from sparse calibration to prediction. Sections S6--S8 document the partitions, a complete query and material-level comparisons. Sections S9--S12 cover the role of each output, regularization, other targets and numerical checks. Sections S13 and S14 describe the composite plate and its paired controls.
\clearpage
\section{From measured curves to the physical reference}
Let $N_{\rm raw}$ denote record length and $L_s=N_{\rm raw}/4$ the number of labeled samples on a calibration path. Long records have 3,216 samples at 500 kHz and 2,016 at 800 kHz. Flux density $B$ is in tesla and field $H$ in A/m. Each support set determines its own quantities below. Material and temperature identify a condition and are not network inputs.

\subsection{Inputs on the original sampling grid}
Index a path from zero. For $0\leq j<N_{\rm raw}$, set $\widetilde B_j=B_j$. For indices outside this range set $\widetilde B_j=B_{j\bmod(N_{\rm raw}-1)}$. In particular the observed final sample is retained when $j=N_{\rm raw}-1$. For the current set of calibration paths, let $B_\circ$ be the largest absolute $B$ on the calibration grid, $R_*$ the root mean square (RMS) of $B_t-\widetilde B_{t-1}$ at those indices and $H_*$ the RMS of the observed $H$ there. All three scales use the $n$ support records together. With $b_t=B_t/B_\circ$, define
\begin{equation}\label{ms:rates}
 r_{t,j}=\frac{\widetilde B_{t+j}-B_t}{jR_*}\quad(j\ne0),
 \qquad
 \ell_{t,j}=\frac{\widetilde B_{t+j+1}-\widetilde B_{t+j}}{R_*}.
\end{equation}
Both offsets refer to native sample intervals even on the calibration grid. Write $r_{\pm j}=(r_{t,-j},r_{t,j})$ and $\ell_{a:b}=(\ell_{t,a},\ldots,\ell_{t,b})$, with the last index included.

For each width $q\in\{0.003,0.012,0.04,0.1\}$~T in the listed order, drive a stop element with the concatenated sequence $U=(B_0,\ldots,B_{N_{\rm raw}-2},B_0,\ldots,B_{N_{\rm raw}-1})$. Set $a_{q,0}=0$ and use
\begin{equation}
 a_{q,j}=\operatorname{clip}(a_{q,j-1}+U_j-U_{j-1},-q,q),
 \qquad S_{q,t}=a_{q,N_{\rm raw}-1+t}/q .
\end{equation}
The first pass through the trace approximates the magnetic history under a nearly periodic continuation of the input. Denote the four outputs by $S$ and their second entry by $S_2$. Suppressing $t$, form
\begin{align}
 F&=(r_{\pm1},r_{\pm3},S_2),\nonumber\\
 J&=(2r_{\pm10},2r_{\pm40},4r_{\pm80},4r_{\pm160},
           4r_{\pm320},4r_{\pm640},S),\nonumber\\
 x&=(4b,F,J,\ell_{-4:3}),\qquad
 u=(b,b^3,\xi(b),S,\ell_{-4:3}),\label{ms:descriptor}\\
 \xi(b)&=\operatorname{sgn}(b)\big[\min(|b|,1)^5+5\max(|b|-1,0)\big].\nonumber
\end{align}
The 30-dimensional vector $x$ repeats $S_2$, once in $F$ and once in $J$. The 15-dimensional vector $u$ uses a tangent extension of the fifth power beyond the calibration amplitude and leaves the cubic term unchanged.

\subsection{Fitting the reference model}
Use $H$ in units of $H_*$ until the final rescaling. For support path $i$, set $\omega_i=1/\max(0.1,\operatorname{RMS}(H_i))$. The reference fit uses the measured waveform before temporal centering,
\begin{equation}\label{ms:coef}
 c=\arg\min_z\left\{
 \frac{1}{n L_s}\sum_{i,t}\omega_i^2(H_{it}-u_{it}^{\top}z)^2+
 2\times10^{-5}\|z\|_2^2\right\}.
\end{equation}
The sum covers support indices only. For any path in the condition, $v_j=c_ju_j$ and $H_0=\sum_{j=1}^{15}v_j$. The same $c$, $B_\circ$, $R_*$ and $H_*$ apply to all its queries. The fit imposes no sign constraints. The data provide measurements of the total field only. The individual terms serve as predictors.
\section{Preliminary fit and the retained design}

\subsection{Source-trained features}

The neural features follow a common, frozen source model. The 45 inputs are $[x,v]$, where $x$ is the vector in Eq.~\eqref{ms:descriptor} and $v$ contains the signed fitted contributions. Let $z=[x,v]W_0$ and let $f$ consist of affine maps of widths 32 and 165, each followed by a Gaussian error linear unit. With $W_0$ of size $45\times45$, set
\begin{equation}
 h=\tfrac12(f(z)-f(-z)),\qquad
 \Psi=0.2\frac{h-\bar h}{\sqrt{\operatorname{mean}(h-\bar h)^2+10^{-5}}}.
\end{equation}
Compute each feature's mean and variance over support curves and sparse positions, then reuse them on queries. The learned prior $\mu$ has 165 entries. The parameter count is $45^2+46\cdot32+33\cdot165+165=9107$. The encoder starts from an earlier 480-step source fit followed by 192 continuation steps using 176 distinct source trajectories at 800 kHz. A previous allocation model supplies a vector of source-averaged variances for each budget and initialization. Neither the encoder nor the variance vector is optimized in the present allocation comparisons.

\subsection{Coordinates, normalization and compression}

Let $T$ stack the centered level and period contrast after applying $\omega_i$ to the sparse support for each curve. The contrast multiplier is $\sqrt{32768}$. Write $T\Psi=[G,H_a]$ with 150 and 15 columns and $U=Tu$. Let $N$ be the number of stacked rows, $\rho=8N$ and $M_G=I-G(G^\top G+\rho I)^{-1}G^\top$. Define $\ell(p)=\sqrt{\max(10^{-12},p^\top M_Gp)}$. The original physical directions use the following scales and preliminary design,
\begin{align}
 s_j&=5\operatorname{clip}\!\left(
 \frac{\ell(H_{a,j})}{\max(10^{-5},\ell(U_j))},0.002,50\right),\\
 Z_0&=[G,U\diag(s)]\diag(\sqrt{v_{\rm src}})=[G_0,U_0],\\
 r&=\rho^{-1/2}\{T(y-H_0)-[G,H_a]\mu\}.
\end{align}
Here $v_{\rm src}$ denotes the 165 positive source variances and $y=H/H_*$. They are unrelated to the vector $v$ of fitted physical contributions. Solve the unit-penalty ridge problem with response $r$ and design $Z_0/\sqrt\rho$. All preliminary predictions include the original prior. An orthogonal rotation of $U_0$ uses the eigenvectors of the symmetric part of $U_0^\top M_{G_0}U_0/\rho$. All 15 rotated columns are retained. This rotation does not affect the unit-penalty fit. If $V$ contains the 135 leading right singular vectors of $G_0$, the retained design is $[G_0V,U_0^{\rm rot}]/\sqrt\rho$. Query columns use precisely the same right transformations without the support operation or the common factor $\rho^{-1/2}$.

Build three sequences on the native grid from normalized flux, the reference and the preliminary field. The preliminary field adds its fitted correction and prior to the reference after passing their sum through $I-0.95U_L^2$, where $U_L$ is a reflected box mean of width $4L+1$. Apply the native period contrast with reflection, then shift each sequence with reflection by each signed offset in ascending order. The shift index is added to time. The offsets are $0$ and $\pm2,\pm4,\pm6,\pm8,\pm11,\pm17,\pm24$. Let $P^0$ contain the resulting sparse support columns transformed by $T/\sqrt\rho$. With $M=I-A(I+A^\top A)^{-1}A^\top$ for the retained design $A$, compute
\begin{equation}
 p_\ell=\frac{p_\ell^0}{\sqrt{\max(10^{-12},(p_\ell^0)^\top M p_\ell^0)}},
 \qquad d_\ell=Mp_\ell,\quad e=Mr .
\end{equation}
The native evaluation of a candidate uses its support denominator. The only use of a dense measured field on a source query is to form a loss. On a target query the field enters only the final score.

\section{Observation and direction features}

\subsection{The 29 common coordinates}

To specify the local network inputs, write $l(a)=\log\max(|a|,10^{-8})$, $S(a)$ for RMS within the current curve and block, and $J(a)$ for an 11-position local RMS in the same block, truncated at its ends. Use $S(a)=\sqrt{\operatorname{mean}(a^2)+10^{-12}}$ and a floor of $10^{-9}$ for $J$. The blocks are the centered field and period contrast. Define $C(a,b)=\operatorname{asinh}(ab/[S(a)S(b)])$. Before division by $\sqrt\rho$, let $r_0$ denote the preliminary regression target, $p_0$ the fitted increment, $f_0=r_0-p_0$ and $X_0=[G,U\diag(s)]$. Let $c_0$ and $c$ be the target and residual on a support curve omitted from the preliminary fit. The other $n-1$ curves supply the reference, scales, neural statistics and coefficients. The omitted curve supplies its own metric weight. These residuals precede output filtering.

For sparse time index $t$, put $d=\min(t,L_s-1-t)$, $b_{\rm ind}=1$ in the contrast block and zero otherwise. Write $T'$ for $T$ without $\omega_i$. Use row norms for $X_0$. The inputs occur in the following order, with curve or block summaries repeated at every relevant position.
\begin{align}
 u_{1:11}=\big(&b_{\rm ind},|t/(L_s-1)-0.5|,l(d+1),|4b_t|,l(r_{t,-1}),\nonumber\\
 &l(T'(4b)),l(TH_0),l(S(TH_0)),\nonumber\\
 &l(\norm{X_{0,1:150}}),l(\norm{X_{0,151:165}}),l(\omega_i)\big),\\
 u_{12:19}=\big(&l(r_0),l(f_0),l(p_0),l(J(f_0)),l(S(f_0)),\nonumber\\
 &l(S(r_0)),C(f_0,r_0),l(Ty)\big),\\
 u_{20:29}=\big(&l(c),l(c_0),l(J(c)),l(S(c)),l(S(c_0)),C(f_0,c),C(c_0,c),\nonumber\\
 &\operatorname{asinh}(300g),l(g_{\rm abs}+10^{-6}),\operatorname{asinh}(g/S(g))\big).
\end{align}
Here $g$ and $g_{\rm abs}$ summarize the influence on an omitted curve. For each fold, form the response residual $f_{\rm val}$ after filtering on the sparse grid and taking the period contrast. Let $Z$ be the corresponding map for coefficients, $X$ the unscaled training design, $R$ the training target, $N_f$ its length, $\alpha$ the preliminary fit and $V_f=(X^\top X/(8N_f)+\diag(1/v_{\rm src}))^{-1}$. For a row $x_t^\top$ included in training, compute
\begin{equation}
 g_{t,f}=\frac{(R_t-x_t^\top\alpha)\,x_t^\top V_f Z^\top f_{\rm val}}
 {8\norm{f_{\rm val}}\norm{\mathcal R_{L/4}y_{\rm val}}}.
\end{equation}
Average $g_{t,f}$ and $|g_{t,f}|$ separately over the $n-1$ folds containing the row. The common factor $N_f$ relative to the negative derivative of a single validation error makes this a scaled influence statistic. The two box filters on the sparse grid have width $L+1$.
\subsection{The 12 local response coordinates}

Set $L_0(x)=\log\max(|x|,10^{-10})$. Use $R=D$ for conditional responses or $R=P$ for the direct control. For each channel $k$ and observation row $t$, put $z_j=R_{t,kj}(R_{kj}^{\top}e)$, $u=\sum_j z_j$, $b=\norm{z}$ and $a=\norm{(R_{t,kj})_j}$. For each of the three channels the four entries are
\begin{equation}
 L_0(a),\quad L_0(b),\quad L_0(u),\quad
 \operatorname{asinh}\!\left(\frac{ue_t}{b\,\operatorname{RMS}(e)+10^{-15}}\right).
\end{equation}
Use floors of $10^{-10}$ for $a,b$. Concatenate by statistic and then by channel. The signed term is formed before the logarithm removes sign.

\subsection{The 18 coordinates of a candidate}

For column $x=R_\ell$ with direct counterpart $p=P_\ell$, define $a_i=x_i^\top e_i$, $b_i=x_i^\top r_i$, $s_i=\norm{x_i}$ over each curve. Let $F$ denote RMS over the displayed vector, $\kappa(u)=|\bar u|/(F(u)+10^{-14})$ and $C_x(v)=x^\top v/\sqrt{\max(10^{-25},\norm{x}^2\norm{v}^2)}$. Use a population standard deviation for the $s_i$. Let $x_c$ contain just the contrast rows and $x_H$ be the reference-channel column at the same shift. In order, the coordinates are
\begin{align*}
 &L_0(F(x)),\quad L_0(F(p)),\quad L_0(F(x)/F(p)),\quad C_x(p),\\
 &L_0(\textstyle\sum_i a_i),\quad L_0(\textstyle\sum_i b_i),\quad
 L_0(C_x(e)),\quad L_0(C_x(r)),\\
 &\kappa(a),\quad\kappa(b),\quad
 \operatorname{sd}(s)/(F(s)+10^{-14}),\quad C_x(e)C_x(r),\\
 &L_0(F(x_c)/F(x)),\quad C_x(x_H),\quad L_0(F(r)),\quad L_0(F(e)),\\
 &L_0(F(r-e)),\quad L_0\!\left(\textstyle\sum_i|a_i|/\max(10^{-12},\sum_i s_i)\right).
\end{align*}
RMS here adds $10^{-16}$ inside the square root. The two multilayer perceptrons receive 29 plus 12 coordinates per row and 18 plus three messages per column. Means and sample standard deviations are fitted over training episodes, using every nineteenth row starting at the first and all candidate columns. The standard deviation has a lower bound of 0.04. Standardized inputs are clipped to $[-4,4]$.

\section{Training through the weighted fit}

For a matrix $R$ as above, define $L_{t\ell}=|R_{t\ell}|/\sum_v|R_{v\ell}|$ and $B_{t\ell}=L_{t\ell}/\sum_vL_{tv}$ with denominators floored at $10^{-12}$. The row perceptron gives $z_t\in\mathbb R^3$. A column receives $\sum_t L_{t\ell}z_t$. Its perceptron returns $(v_{kj},b_{kj},c_{kj})$. With $s_a(x)=a\tanh(x/a)$, $N$ observation rows and trainable offsets $\gamma,\eta$, the complete rule is
\begin{align}
 w_t&=N\operatorname{softmax}_{t}\left[s_{2.5}\left(z_{t1}+\sum_{\ell} B_{t\ell}c_{\ell}\right)\right],\\
 \pi_{kj}&=\operatorname{softmax}_k[s_3(v_{kj}+\gamma_{kj})],\\
 a_j&=\sqrt{10}\exp s_{2.5}\left(\sum_k\pi_{kj}(b_{kj}+\eta_{kj})\right),\\
 \alpha_{kj}&=a_j\pi'_{kj},\quad
q_j=\sum_k\pi'_{kj}p_{kj},\quad X=[A,a_1 q_1,\ldots,a_{15}q_{15}].
\end{align}
The unit penalty on $\beta^{\rm dir}_j$ induces $\lambda_j=a_j^{-2}$ on the net coefficient $\delta_j=a_j\beta^{\rm dir}_j$ of $q_j$. Adaptive mixing uses $\pi'=\pi$. Shared mixing uses $\pi'=\operatorname{softmax}_k[s_3(\gamma)]$. The latter replacement leaves the scale equation unchanged. All offsets start at zero. Each hidden layer has 20 sigmoid-weighted linear units. Each output layer starts with zero biases and Gaussian weights of standard deviation 0.015.

The fit solves $(I+X^\top WX)\beta=X^\top Wr$ with $W=\diag(w)$. Expand the last 15 entries of $\beta$ into 45 entries $\beta^{\rm dir}_j\alpha_{kj}$ and append a one to form $b\in\mathbb R^{196}$. For a source query, form the matrix $Q_{\rm cache}$ of native ripple responses to the retained functions and all 45 candidates after output filtering. Append one column for the ripple of the reference plus filtered prior minus the measured field. Divide all columns by the norm of the measured ripple. The relative error in percent is $100\sqrt{b^\top Q_{\rm cache}^\top Q_{\rm cache}b}$. The cached upper triangle of $Q_{\rm cache}^\top Q_{\rm cache}$ is independent of the allocation parameters. This factorization reduces repeated dense query evaluations while preserving the explicit dependence on $\alpha$ at prediction.

The mean error over six training queries is penalized by
\[0.002\operatorname{mean}_t(\log w_t)^2+0.003\operatorname{mean}_j(\log(a_j/\sqrt{10}))^2.\]
Each step averages three tasks, one per material. The ordered pairs of support size and frequency in kHz are $(2,800),(2,500),(6,800),(6,500)$, repeated cyclically. The temperature index rotates once per cycle with a different initial temperature per material. One of 16 tasks is sampled uniformly in each condition. AdamW uses $0.008/(1+j/280)$ at step $j$, weight decay 0.005 and gradient norm clipping at 0.4. Source validation compares unpenalized errors at 120 and 360 steps. The four additional controls for the confirmation batch run 360 steps.
\section{What changes in each control}

\subsection{Observation weighting with a common dictionary}

Ordinary residual weighting uses coordinates 1--19 of the common vector. Cross-curve weighting uses all 29. Both zero the 12 local response coordinates, the response connections and the task-dependent column proposals. They retain trainable common offsets for all mixtures and scales. The uniform control also sets $w_t=1$. In each case the final candidate bank and its conditional normalization remain intact. The preliminary readout is reported separately because it retains 150 neural and 15 original physical columns.

The Meta-Weight-Net adaptation \cite{mw} uses $f_0^2/\operatorname{mean}(f_0^2)$ or its $\log(1+x)$ transform. A scalar input, 100 rectified linear units and a sigmoid output give a positive weight, floored at $10^{-6}$ and divided by the row mean. The 301 parameters of this mapping are trained on the same source queries. Its ordinary form uses common column offsets. The confirmation control called loss and direction scales retains the complete conditional direction calculation and its internal row messages but replaces the final observation weights by the loss map. Its final mixture proportions are shared.

The validation-gradient adaptation \cite{ren} retains $\max(0,g_t)$, rescales to mean one and falls back to uniform weights when the positive sum is at most $10^{-12}$. Report both this full rule and its shrinkage $0.98+0.02w_t$. The Huber and Cauchy controls use $v_t=0.67448975|f_{0,t}|/(8\operatorname{median}|f_0|)$ with a median floor of $10^{-10}$. Normalize $1/\max(1,v_t)$ or $1/(1+v_t^2)$ to mean one. Huber uses one update at two curves and three updates at six, recomputing residuals using the preliminary design. Cauchy uses one update. These rules use the common direction allocation fitted with uniform observation weights. The adaptations test how the weighting functions behave in this fit. Their objectives and information differ from the original classification experiments.

\subsection{Networks trained with restricted decisions}

The observation-only network keeps the 12 conditional row coordinates but suppresses links and column proposals. The direction-only network keeps all computations except that the final observation weights are one. The fixed-direction model with messages keeps both messages but learns a single set of offsets for the final column allocation across both budgets and frequencies. A no-message network keeps both local feature sets and suppresses both messages. Sharing the final scales constrains $a_j$ to the value computed from the offsets alone and leaves task-dependent proportions active. The shared-mixing network constrains only the final proportions. All of these are separate training runs.

The direct control replaces $D$ by $P$ in both feature sets and the links. It retains the conditional residual $e$ and normalization of $P$. In the grouped controls the 45 links use three standardized coordinates and 15 equally spaced centers in $[-2,2]$. The in-fit version uses coordinates $(13,12,15)$ with the ten cross-curve entries zeroed. The cross-curve version uses $(13,20,27)$. For each selected coordinate $x$ and center $c$, the link is proportional to $\exp(-(x-c)^2/(2\cdot0.68^2))$. Normalize across rows with a denominator floor of $10^{-9}$. The additional 12 row features are twice the hyperbolic tangent of coordinates 12--23. Each column receives the weighted mean of coordinates 12--29 and the three row outputs. The return uses the same row normalization as the proposed model. The group index controls a real candidate throughout. Both grouped controls were constructed for this comparison.

\subsection{Interventions without retraining}

Average observation weights first over curves at corresponding positions and then over source training episodes for each budget, frequency and initialization. Retain separate means for the two blocks, linearly interpolating with aligned endpoints if lengths differ. Replicate over support curves and normalize the mean. Average the direction loadings $\alpha$ and the proportions separately over source tasks. A scale replacement uses $\sum_k\bar\alpha_{kj}$. With shared mixing, replacing the complete loading is equivalent to replacing its scale. No replacement alters messages or estimates a mean from target labels.

Two cyclic shifts deliberately break correspondence. The column shift moves the 45 candidate feature vectors and their links by seven positions, without moving the actual basis. The row shift moves the 12 local coordinates and links by 113 stacked positions, keeping the common inputs fixed. The channel tests place the entire scale on one of the three channels in the final regression. These perturbations test a trained computation and include any effect of changing its input distribution.
\clearpage
\section{Data partitions and source selection}
The reference dataset is the Princeton MagNet transient training-ready release \cite{magdata}. The analysis uses separate material, temperature and frequency groups. For the new records, take every third flux sample starting at zero. Center the resulting vector, divide by its Euclidean norm and exclude an input if the absolute inner product with any preceding vector of the same condition exceeds 0.995. This screen uses no field values. Previously used sequence identifiers are excluded before permutation.

For each of the 18 main target conditions, the first two groups of 136 eligible records each provide 64 queries followed by 12 disjoint blocks of six calibration curves. The next 88 records provide 40 queries and eight disjoint blocks of six. The first two curves of each block define the smaller budget. All 6,480 records across these three batches have distinct sequence identifiers. The labels of one calibration block are never pooled with those of another to improve a prediction.

\begin{table}[!htbp]\centering\small\setlength{\tabcolsep}{2.6pt}
\caption{Distinct record counts within each cohort. The first, second and confirmation batches are disjoint. The last column counts queries once, regardless of the number of calibrations.}\label{tab:scohorts}
\begin{tabular*}{\linewidth}{@{\extracolsep{\fill}}lrrrr@{}}\toprule
Cohort & Materials & Conditions & Support & Queries\\\midrule
First batch & 6 & 18 & 1296 & 1152 \\
Second batch & 6 & 18 & 1296 & 1152 \\
800 kHz, new records & 2 & 6 & 323 & 168 \\
800 kHz, six materials & 6 & 18 & 801 & 804 \\
500 kHz, first replay & 6 & 18 & 1296 & 1152 \\
500 kHz, second replay & 6 & 18 & 1296 & 1152 \\
800 kHz, three materials & 3 & 9 & 608 & 550 \\
800 kHz, short & 4 & 12 & 386 & 288 \\
500 kHz, short & 5 & 15 & 595 & 360 \\
Confirmation & 6 & 18 & 864 & 720 \\
\bottomrule\end{tabular*}
\end{table}

The six main materials are 3C94, 3E6, 3F4, 77, N27 and N30. The 800 kHz three-material replay uses N27, N30 and N49. Its new two-material counterpart uses N27 and N49. The short 800 kHz records use 3C92, FEC007, FEC014 and T37. The short 500 kHz records also include 3C95. Earlier cohorts can overlap in material or record history. They are reported separately.

\clearpage
\subsection{Selection on the source materials}
The allocation networks use 3C90, N87 and 78 at three temperatures and two frequencies. The training episodes contain 2,441 distinct records. In a given condition, 16 episodes each use six support and six query paths. A training record can be used in multiple episodes. Each validation condition uses six disjoint sets of six support curves and a common set of 12 queries. The 864 distinct validation records are separate from the allocation training pool. The counts describe this stage only. The encoder already carries information from earlier source fitting.

\begin{table}[!htbp]\centering\small\setlength{\tabcolsep}{2.6pt}
\caption{Validation relative ripple error (\%) over the two frequencies and two budgets. Selection between the two training durations uses only the source tasks.}\label{tab:ssource}
\begin{tabular*}{\linewidth}{@{\extracolsep{\fill}}lrr@{}}\toprule
Allocation rule & 120 steps & 360 steps\\\midrule
Residual weighting & 4.7415 & 4.7083 \\
Cross-curve weighting & 4.6997 & 4.6747 \\
Meta-Weight-Net & 4.7494 & 4.7323 \\
Log-loss weighting & 4.7435 & 4.7218 \\
Uniform row weights & 4.7554 & 4.7388 \\
Observations only & 4.7018 & 4.6739 \\
Directions only & 4.7279 & 4.7079 \\
Fixed directions with messages & 4.7004 & 4.6732 \\
No messages & 4.6717 & 4.6570 \\
Direct direction features & 4.6716 & 4.6493 \\
Direct responses & 4.6611 & 4.6459 \\
In-fit residual groups & 4.7317 & 4.6867 \\
Cross-curve groups & 4.6824 & 4.6595 \\
Shared mixing & 4.6749 & 4.6518 \\
Shared scales & 4.6978 & 4.6693 \\
Adaptive mixing & 4.6649 & 4.6535 \\
\bottomrule\end{tabular*}
\end{table}

The lower validation error for every row occurred at the later checkpoint. Each of three initializations was then evaluated without averaging predictions. The third-batch choice between adaptive and shared mixing used evidence from the first two batches. It is distinct from the selection of training duration on source data. The confirmation batch was reserved for the ensuing comparison.

\clearpage
\section{A complete query and its residual}

The illustration uses 3C94 at $25\,^\circ$C, 500 kHz, the first calibration draw, the first two curves, the first initialization and the first query of the confirmation batch. In the source file for this material and frequency the zero-based support indices are 122 and 523 and the query index is 115. This selection follows the record order and does not use an error threshold.

\begin{figure}[!htbp]\centering
\includegraphics{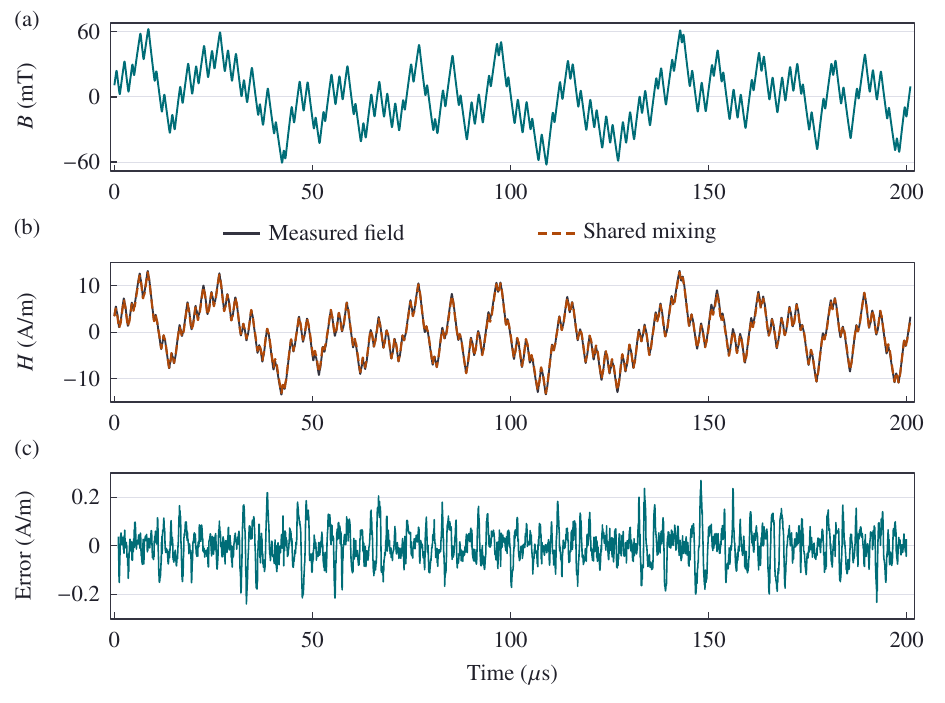}
\caption{The full known excitation (a), the measured and predicted magnetic field (b) and the period contrast of measured minus predicted field (c). The last trace uses only valid centers. The prediction uses shared mixing.}\label{fig:waveform}
\end{figure}

The native field has 3,216 samples. A centered 32-interval contrast removes 16 positions from each end when scoring. The reference and preliminary calculation may instead require a candidate at an endpoint. They use the boundary conventions of Sections S1 and S2. Keeping these conventions separate prevents differences in padding from entering the score directly. The two calibration records supply 1,608 measured field values. The 3,184 valid query contrasts are used together to form one relative error.

\clearpage
\begingroup
\renewcommand{\arraystretch}{1.03}
\setlength{\intextsep}{6pt}
\setlength{\textfloatsep}{6pt}
\section{Material-level error and paired inference}
Relative ripple errors (\%) are grouped by batch. The first four columns average the first two batches. The last three refer to confirmation. Groups use cross-curve residuals with the same mixing constraint as the specified model in each batch.
\begin{table}[!htbp]\centering\small\setlength{\tabcolsep}{2.6pt}
\caption{Material means with two calibration curves.}\label{tab:smaterials2}
\begin{tabular*}{\linewidth}{@{\extracolsep{\fill}}lrrrrrrr@{}}\toprule
Material & Ordinary & Cross & Adaptive & Groups & Ordinary & Shared & Groups\\\midrule
3C94 & 5.6043 & 5.5479 & 5.4528 & 5.4762 & 5.8579 & 5.7538 & 5.7449 \\
3E6 & 4.2208 & 4.2039 & 4.2125 & 4.1868 & 3.9693 & 3.9680 & 3.9498 \\
3F4 & 1.3115 & 1.2961 & 1.2733 & 1.2680 & 1.3164 & 1.2665 & 1.2720 \\
77 & 5.5005 & 5.4558 & 5.4081 & 5.4024 & 5.2735 & 5.1726 & 5.1653 \\
N27 & 4.4780 & 4.4180 & 4.3690 & 4.3655 & 4.1279 & 3.9755 & 3.9836 \\
N30 & 5.6742 & 5.6340 & 5.6090 & 5.5816 & 5.0409 & 4.9951 & 5.0034 \\
\bottomrule\end{tabular*}
\end{table}
\begin{table}[!htbp]\centering\small\setlength{\tabcolsep}{2.6pt}
\caption{Material means with six calibration curves.}\label{tab:smaterials6}
\begin{tabular*}{\linewidth}{@{\extracolsep{\fill}}lrrrrrrr@{}}\toprule
Material & Ordinary & Cross & Adaptive & Groups & Ordinary & Shared & Groups\\\midrule
3C94 & 4.9135 & 4.8954 & 4.8312 & 4.8360 & 5.1382 & 5.0745 & 5.0831 \\
3E6 & 3.3748 & 3.3703 & 3.3560 & 3.3550 & 3.3390 & 3.3200 & 3.3186 \\
3F4 & 1.0990 & 1.0969 & 1.0659 & 1.0684 & 1.0772 & 1.0432 & 1.0531 \\
77 & 4.8598 & 4.8380 & 4.7817 & 4.7841 & 4.6300 & 4.5475 & 4.5616 \\
N27 & 3.4979 & 3.4824 & 3.4282 & 3.4244 & 3.4808 & 3.3776 & 3.3960 \\
N30 & 4.2130 & 4.2002 & 4.1948 & 4.1758 & 4.0550 & 4.0251 & 4.0269 \\
\bottomrule\end{tabular*}
\end{table}

\begin{figure}[!htbp]\centering
\includegraphics{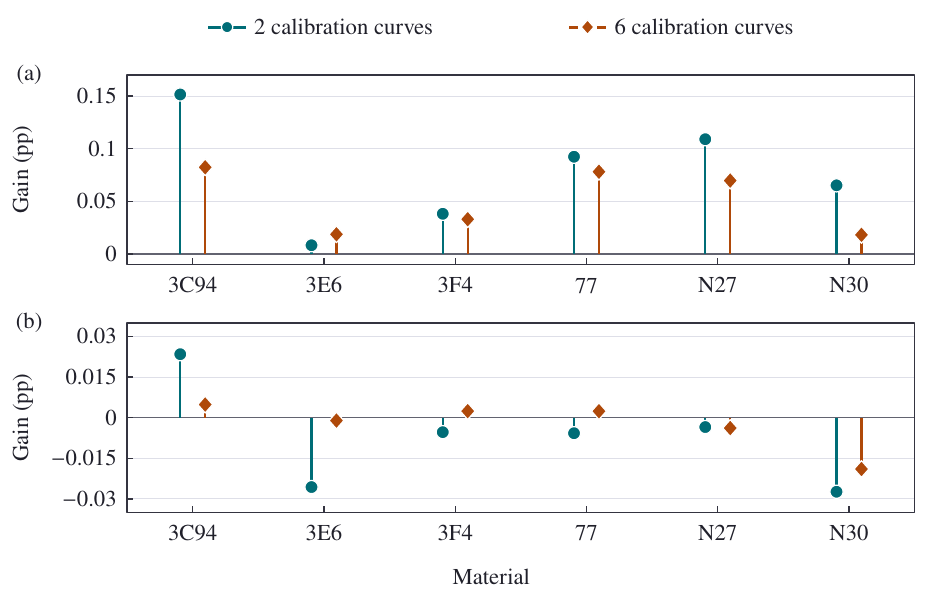}
\caption{Paired reductions on the first two batches relative to ordinary weighting (a) and cross-curve groups (b). Positive differences favor adaptive mixing. Vertical scales differ between comparisons.}\label{fig:material}
\end{figure}
\endgroup
\clearpage
\subsection{How to read the paired differences}
Within a material, first average over query paths for a given calibration, then over calibration draws, temperatures and initializations. For the first two batches form one mean per material by averaging the two results. Subtract the specified method's score from the comparator's score. Denote the mean difference across materials by $\Delta$ in percentage points. Positive values favor the specified method. Use adaptive mixing on the first two batches and shared mixing on confirmation.

Low and High are the 2.5th and 97.5th percentiles of means from all $6^6$ paired material resamples \cite{efron}. The columns $m$ and $s$ count improvements among six materials and three initializations. Min is the smallest of the six means formed by omitting one material. The stability criterion requires $\Delta>0$, $m\ge4$, $s=3$ and Min positive. The two-sided sign-flip value $p$ enumerates $2^6$ assignments and counts absolute means at least as large as observed. This calculation assumes exchangeable signs under its null. The tables are descriptive and use no multiplicity correction.

\begin{table}[!htbp]\centering\small\setlength{\tabcolsep}{2.6pt}
\caption{Paired differences by initialization. The first and last triples refer to the first two batches and the confirmation batch. Numbers in the headings identify the random seeds.}\label{tab:sseeds}
\begin{tabular*}{\linewidth}{@{\extracolsep{\fill}}lrrrrrrr@{}}\toprule
Comparator & $n$ & 93 & 94 & 95 & 93 & 94 & 95\\\midrule
Residual weighting & 2 & 0.0761 & 0.0706 & 0.0857 & 0.0779 & 0.0776 & 0.0718 \\
Residual weighting & 6 & 0.0494 & 0.0488 & 0.0519 & 0.0612 & 0.0522 & 0.0527 \\
Cross-curve weighting & 2 & 0.0411 & 0.0295 & 0.0450 & 0.0467 & 0.0462 & 0.0339 \\
Cross-curve weighting & 6 & 0.0398 & 0.0322 & 0.0408 & 0.0508 & 0.0353 & 0.0426 \\
Meta-Weight-Net & 2 & 0.1270 & 0.0899 & 0.1421 & 0.1290 & 0.0967 & 0.1241 \\
Meta-Weight-Net & 6 & 0.0930 & 0.0523 & 0.0942 & 0.1030 & 0.0541 & 0.0933 \\
Validation gradient & 2 & 0.1215 & 0.1553 & 0.1477 & 0.1268 & 0.1488 & 0.1293 \\
Validation gradient & 6 & 0.0850 & 0.1028 & 0.0951 & 0.0950 & 0.1023 & 0.0942 \\
Observations only & 2 & 0.0361 & 0.0280 & 0.0390 & 0.0442 & 0.0421 & 0.0262 \\
Observations only & 6 & 0.0344 & 0.0301 & 0.0282 & 0.0452 & 0.0336 & 0.0301 \\
Directions only & 2 & 0.0706 & 0.0828 & 0.1080 & 0.0757 & 0.1094 & 0.0855 \\
Directions only & 6 & 0.0419 & 0.0495 & 0.0356 & 0.0532 & 0.0513 & 0.0395 \\
\bottomrule\end{tabular*}
\end{table}

The comparisons reuse the same support draws and queries. The three seeds describe variation in initialization. They do not add materials to the analysis. The two budgets also share curves, so their signs are dependent. Differences use full-precision scores and can differ in the last displayed digit from subtracting printed means.

\clearpage
\subsection{Differences on each of the first two batches}
\begin{table}[!htbp]\centering\small\setlength{\tabcolsep}{2.6pt}
\caption{First batch. Differences refer to adaptive mixing. Each budget uses 1,152 query curves.}\label{tab:sh500}
\begin{tabular*}{\linewidth}{@{\extracolsep{\fill}}lrrrrrrr@{}}\toprule
Comparator & $n$ & $\Delta$ & Low & High & $m$ & $s$ & Min\\\midrule
Residual weighting & 2 & 0.0709 & 0.0357 & 0.1081 & 6 & 3 & 0.0562 \\
Cross-curve weighting & 2 & 0.0372 & 0.0139 & 0.0650 & 5 & 3 & 0.0255 \\
Meta-Weight-Net & 2 & 0.1101 & 0.0710 & 0.1507 & 6 & 3 & 0.0918 \\
Validation gradient & 2 & 0.1333 & 0.0844 & 0.1858 & 6 & 3 & 0.1108 \\
Observations only & 2 & 0.0330 & 0.0070 & 0.0594 & 5 & 3 & 0.0220 \\
Directions only & 2 & 0.0786 & 0.0531 & 0.1022 & 6 & 3 & 0.0714 \\
Cross-curve groups & 2 & $-0.0121$ & $-0.0238$ & $-0.0002$ & 1 & 0 & $-0.0171$ \\
\midrule
Residual weighting & 6 & 0.0519 & 0.0313 & 0.0709 & 6 & 3 & 0.0463 \\
Cross-curve weighting & 6 & 0.0400 & 0.0244 & 0.0554 & 6 & 3 & 0.0350 \\
Meta-Weight-Net & 6 & 0.0816 & 0.0557 & 0.1085 & 6 & 3 & 0.0728 \\
Validation gradient & 6 & 0.0974 & 0.0671 & 0.1278 & 6 & 3 & 0.0877 \\
Observations only & 6 & 0.0328 & 0.0189 & 0.0466 & 6 & 3 & 0.0279 \\
Directions only & 6 & 0.0426 & 0.0342 & 0.0502 & 6 & 3 & 0.0399 \\
Cross-curve groups & 6 & $-0.0019$ & $-0.0093$ & 0.0040 & 4 & 2 & $-0.0036$ \\
\bottomrule\end{tabular*}
\end{table}
\begin{table}[!htbp]\centering\small\setlength{\tabcolsep}{2.6pt}
\caption{Second batch. The records are disjoint from those above. The materials and the fitted networks are the same.}\label{tab:sr500}
\begin{tabular*}{\linewidth}{@{\extracolsep{\fill}}lrrrrrrr@{}}\toprule
Comparator & $n$ & $\Delta$ & Low & High & $m$ & $s$ & Min\\\midrule
Residual weighting & 2 & 0.0840 & 0.0422 & 0.1262 & 6 & 3 & 0.0691 \\
Cross-curve weighting & 2 & 0.0398 & 0.0130 & 0.0687 & 5 & 3 & 0.0290 \\
Meta-Weight-Net & 2 & 0.1293 & 0.0853 & 0.1792 & 6 & 3 & 0.1108 \\
Validation gradient & 2 & 0.1497 & 0.0970 & 0.2076 & 6 & 3 & 0.1261 \\
Observations only & 2 & 0.0358 & 0.0087 & 0.0641 & 5 & 3 & 0.0239 \\
Directions only & 2 & 0.0957 & 0.0662 & 0.1237 & 6 & 3 & 0.0884 \\
Cross-curve groups & 2 & $-0.0026$ & $-0.0197$ & 0.0149 & 2 & 1 & $-0.0099$ \\
\midrule
Residual weighting & 6 & 0.0482 & 0.0252 & 0.0713 & 6 & 3 & 0.0409 \\
Cross-curve weighting & 6 & 0.0352 & 0.0149 & 0.0536 & 5 & 3 & 0.0295 \\
Meta-Weight-Net & 6 & 0.0780 & 0.0482 & 0.1095 & 6 & 3 & 0.0680 \\
Validation gradient & 6 & 0.0913 & 0.0554 & 0.1283 & 6 & 3 & 0.0797 \\
Observations only & 6 & 0.0290 & 0.0116 & 0.0450 & 5 & 3 & 0.0236 \\
Directions only & 6 & 0.0421 & 0.0324 & 0.0516 & 6 & 3 & 0.0391 \\
Cross-curve groups & 6 & $-0.0028$ & $-0.0096$ & 0.0018 & 3 & 1 & $-0.0040$ \\
\bottomrule\end{tabular*}
\end{table}
The two batches provide repeated observations within the same materials. The next two tables combine them before resampling.

\clearpage
\subsection{Differences after averaging within material}
\begin{table}[!htbp]\centering\footnotesize\setlength{\tabcolsep}{2.6pt}
\caption{First two batches with two curves. Adaptive mixing is the reference.}\label{tab:sbase2}
\begin{tabular*}{\linewidth}{@{\extracolsep{\fill}}lrrrrrrr@{}}\toprule
Comparator & $\Delta$ & Low & High & $m$ & $s$ & Min & $p$\\\midrule
Residual weighting & 0.07745 & 0.04131 & 0.11567 & 6 & 3 & 0.06264 & 0.031 \\
Cross-curve weighting & 0.03854 & 0.01397 & 0.06396 & 5 & 3 & 0.02723 & 0.062 \\
Meta-Weight-Net & 0.11967 & 0.07834 & 0.16450 & 6 & 3 & 0.10129 & 0.031 \\
Log-loss weighting & 0.10050 & 0.06195 & 0.14201 & 6 & 3 & 0.08255 & 0.031 \\
Validation gradient & 0.14149 & 0.09265 & 0.19637 & 6 & 3 & 0.11847 & 0.031 \\
Observations only & 0.03438 & 0.00866 & 0.06129 & 5 & 3 & 0.02294 & 0.062 \\
Directions only & 0.08715 & 0.06368 & 0.11008 & 6 & 3 & 0.07995 & 0.031 \\
Fixed directions with messages & 0.03567 & 0.01466 & 0.05994 & 5 & 3 & 0.02503 & 0.062 \\
Direct responses & $-0.01499$ & $-0.03610$ & 0.00728 & 2 & 0 & $-0.02312$ & 0.250 \\
In-fit residual groups & 0.01520 & $-0.00143$ & 0.03183 & 5 & 3 & 0.00877 & 0.188 \\
Cross-curve groups & $-0.00734$ & $-0.01950$ & 0.00599 & 1 & 0 & $-0.01350$ & 0.281 \\
Shared mixing & $-0.01840$ & $-0.03096$ & $-0.00863$ & 0 & 0 & $-0.02125$ & 0.031 \\
No messages & 0.00125 & $-0.00659$ & 0.00903 & 3 & 2 & $-0.00154$ & 0.906 \\
\bottomrule\end{tabular*}
\end{table}
\begin{table}[!htbp]\centering\footnotesize\setlength{\tabcolsep}{2.6pt}
\caption{First two batches with six curves. Adaptive mixing is the reference.}\label{tab:sbase6}
\begin{tabular*}{\linewidth}{@{\extracolsep{\fill}}lrrrrrrr@{}}\toprule
Comparator & $\Delta$ & Low & High & $m$ & $s$ & Min & $p$\\\midrule
Residual weighting & 0.05005 & 0.02909 & 0.07064 & 6 & 3 & 0.04358 & 0.031 \\
Cross-curve weighting & 0.03758 & 0.01965 & 0.05439 & 6 & 3 & 0.03225 & 0.031 \\
Meta-Weight-Net & 0.07981 & 0.05315 & 0.10911 & 6 & 3 & 0.07087 & 0.031 \\
Log-loss weighting & 0.06444 & 0.04237 & 0.08890 & 6 & 3 & 0.05719 & 0.031 \\
Validation gradient & 0.09432 & 0.06276 & 0.12882 & 6 & 3 & 0.08368 & 0.031 \\
Observations only & 0.03092 & 0.01514 & 0.04575 & 6 & 3 & 0.02577 & 0.031 \\
Directions only & 0.04233 & 0.03401 & 0.04994 & 6 & 3 & 0.03967 & 0.031 \\
Fixed directions with messages & 0.02953 & 0.01448 & 0.04400 & 6 & 3 & 0.02423 & 0.031 \\
Direct responses & 0.00075 & $-0.00808$ & 0.01315 & 1 & 2 & $-0.00493$ & 1.000 \\
In-fit residual groups & 0.01031 & 0.00261 & 0.01822 & 5 & 2 & 0.00732 & 0.094 \\
Cross-curve groups & $-0.00236$ & $-0.00942$ & 0.00265 & 3 & 1 & $-0.00380$ & 0.719 \\
Shared mixing & $-0.00630$ & $-0.01290$ & $-0.00082$ & 1 & 0 & $-0.00771$ & 0.062 \\
No messages & 0.00143 & 0.00059 & 0.00228 & 6 & 3 & 0.00113 & 0.031 \\
\bottomrule\end{tabular*}
\end{table}
Shared mixing was among the alternatives evaluated here. Its lower error motivated the constrained model chosen for confirmation. The intervals above are conditional on the set of materials available during that decision.

\clearpage
\subsection{Differences on the confirmation batch}
\begin{table}[!htbp]\centering\footnotesize\setlength{\tabcolsep}{2.6pt}
\caption{Confirmation with two curves. Shared mixing is the reference.}\label{tab:sconfirm2}
\begin{tabular*}{\linewidth}{@{\extracolsep{\fill}}lrrrrrrr@{}}\toprule
Comparator & $\Delta$ & Low & High & $m$ & $s$ & Min & $p$\\\midrule
Residual weighting & 0.07574 & 0.03506 & 0.11748 & 6 & 3 & 0.06040 & 0.031 \\
Cross-curve weighting & 0.04227 & 0.01783 & 0.06849 & 6 & 3 & 0.03133 & 0.031 \\
Meta-Weight-Net & 0.11659 & 0.07418 & 0.15943 & 6 & 3 & 0.10101 & 0.031 \\
Log-loss weighting & 0.09934 & 0.05797 & 0.14151 & 6 & 3 & 0.08406 & 0.031 \\
Validation gradient & 0.13494 & 0.09590 & 0.17662 & 6 & 3 & 0.11962 & 0.031 \\
Loss and direction scales & 0.06579 & 0.04657 & 0.08346 & 6 & 3 & 0.05986 & 0.031 \\
Observations only & 0.03747 & 0.01131 & 0.06415 & 5 & 3 & 0.02632 & 0.094 \\
Directions only & 0.09021 & 0.06568 & 0.11411 & 6 & 3 & 0.08365 & 0.031 \\
Direct responses & $-0.00156$ & $-0.01192$ & 0.01067 & 2 & 2 & $-0.00707$ & 0.812 \\
In-fit residual groups & 0.02656 & 0.00342 & 0.04399 & 5 & 3 & 0.02097 & 0.094 \\
Cross-curve groups & $-0.00210$ & $-0.01045$ & 0.00517 & 3 & 1 & $-0.00417$ & 0.656 \\
Adaptive mixing & 0.01424 & 0.00105 & 0.02709 & 5 & 2 & 0.00970 & 0.125 \\
Mean observation weights & 0.04539 & 0.01692 & 0.07387 & 5 & 3 & 0.03628 & 0.062 \\
Mean direction scales & $-0.00719$ & $-0.01548$ & 0.00061 & 2 & 0 & $-0.01007$ & 0.188 \\
\bottomrule\end{tabular*}
\end{table}
\begin{table}[!htbp]\centering\footnotesize\setlength{\tabcolsep}{2.6pt}
\caption{Confirmation with six curves. Shared mixing is the reference.}\label{tab:sconfirm6}
\begin{tabular*}{\linewidth}{@{\extracolsep{\fill}}lrrrrrrr@{}}\toprule
Comparator & $\Delta$ & Low & High & $m$ & $s$ & Min & $p$\\\midrule
Residual weighting & 0.05538 & 0.03256 & 0.08064 & 6 & 3 & 0.04580 & 0.031 \\
Cross-curve weighting & 0.04288 & 0.02323 & 0.06384 & 6 & 3 & 0.03444 & 0.031 \\
Meta-Weight-Net & 0.08347 & 0.05388 & 0.11413 & 6 & 3 & 0.07239 & 0.031 \\
Log-loss weighting & 0.06799 & 0.04199 & 0.09672 & 6 & 3 & 0.05731 & 0.031 \\
Validation gradient & 0.09718 & 0.06242 & 0.13356 & 6 & 3 & 0.08485 & 0.031 \\
Loss and direction scales & 0.03657 & 0.02700 & 0.04592 & 6 & 3 & 0.03301 & 0.031 \\
Observations only & 0.03628 & 0.01856 & 0.05506 & 6 & 3 & 0.02871 & 0.031 \\
Directions only & 0.04803 & 0.03591 & 0.06047 & 6 & 3 & 0.04363 & 0.031 \\
Direct responses & 0.00343 & 0.00011 & 0.00782 & 5 & 2 & 0.00142 & 0.094 \\
In-fit residual groups & 0.02091 & 0.01198 & 0.02979 & 6 & 3 & 0.01775 & 0.031 \\
Cross-curve groups & 0.00858 & 0.00323 & 0.01392 & 5 & 3 & 0.00660 & 0.062 \\
Adaptive mixing & 0.00734 & 0.00019 & 0.01586 & 4 & 3 & 0.00361 & 0.156 \\
Mean observation weights & 0.00967 & 0.00401 & 0.01528 & 6 & 3 & 0.00779 & 0.031 \\
Mean direction scales & $-0.00226$ & $-0.00374$ & $-0.00016$ & 1 & 0 & $-0.00325$ & 0.125 \\
\bottomrule\end{tabular*}
\end{table}
In these two tables the grouped, direct and loss-plus-scale controls share their final proportions. The last two entries are post-training replacements in the specified model.

\clearpage
\section{Restrictions during training and replacements after training}
\begin{table}[!htbp]\centering\small\setlength{\tabcolsep}{2.6pt}
\caption{Relative ripple errors (\%). The first pair refers to the first two batches and the second pair to confirmation.}\label{tab:srobust}
\begin{tabular*}{\linewidth}{@{\extracolsep{\fill}}lrrrr@{}}\toprule
Rule & First two, 2 & First two, 6 & Third, 2 & Third, 6\\\midrule
Uniform row weights & 4.5349 & 3.7128 & 4.3284 & 3.6705 \\
Huber weighting & 4.5405 & 3.7278 & 4.3398 & 3.6868 \\
Cauchy weighting & 4.5849 & 3.7649 & 4.3865 & 3.7239 \\
Validation gradient & 4.5289 & 3.7040 & 4.3235 & 3.6618 \\
Full gradient weights & 5.2720 & 4.1063 & 5.1214 & 4.0393 \\
Meta-Weight-Net & 4.5071 & 3.6894 & 4.3052 & 3.6481 \\
Log-loss weighting & 4.4879 & 3.6741 & 4.2879 & 3.6326 \\
Residual weighting & 4.4649 & 3.6597 & 4.2643 & 3.6200 \\
Cross-curve weighting & 4.4260 & 3.6472 & 4.2308 & 3.6075 \\
Adaptive mixing & 4.3874 & 3.6096 & 4.2028 & 3.5720 \\
Shared mixing & 4.3690 & 3.6033 & 4.1886 & 3.5646 \\
\bottomrule\end{tabular*}
\end{table}
\begin{table}[!htbp]\centering\small\setlength{\tabcolsep}{2.6pt}
\caption{The original adaptive model on the third batch. The grouped and direct controls also have adaptive proportions. Positive differences favor the adaptive model.}\label{tab:sthird}
\begin{tabular*}{\linewidth}{@{\extracolsep{\fill}}lrrrr@{}}\toprule
Comparator & Error, 2 (\%) & Error, 6 (\%) & $\Delta_2$ & $\Delta_6$\\\midrule
Residual weighting & 4.26432 & 3.62003 & 0.06151 & 0.04804 \\
Cross-curve weighting & 4.23084 & 3.60753 & 0.02803 & 0.03554 \\
Meta-Weight-Net & 4.30516 & 3.64812 & 0.10235 & 0.07613 \\
Log-loss weighting & 4.28792 & 3.63264 & 0.08511 & 0.06065 \\
Validation gradient & 4.32351 & 3.66183 & 0.12071 & 0.08984 \\
Observations only & 4.22604 & 3.60092 & 0.02323 & 0.02894 \\
Directions only & 4.27878 & 3.61268 & 0.07597 & 0.04070 \\
Fixed directions with messages & 4.22907 & 3.59826 & 0.02626 & 0.02627 \\
Direct responses & 4.19382 & 3.57161 & $-0.00899$ & $-0.00038$ \\
In-fit residual groups & 4.21445 & 3.58209 & 0.01164 & 0.01010 \\
Cross-curve groups & 4.18789 & 3.56805 & $-0.01492$ & $-0.00393$ \\
Adaptive mixing & 4.20281 & 3.57198 & -- & -- \\
\bottomrule\end{tabular*}
\end{table}
The second table keeps the originally specified network as the reference throughout, so that a change in reference does not account for the comparison with observation weighting. The confirmation comparison uses the shared variant and the corresponding constrained controls.

\clearpage
\subsection{Replacing final outputs and moving connections}
\begin{table}[!htbp]\centering\small\setlength{\tabcolsep}{2.6pt}
\caption{Post-training changes to adaptive mixing on the first two batches. The last three channel restrictions preserve the overall scale of each shift.}\label{tab:sperturb}
\begin{tabular*}{\linewidth}{@{\extracolsep{\fill}}lrrrr@{}}\toprule
Intervention & Error, 2 (\%) & Error, 6 (\%) & $\Delta_2$ & $\Delta_6$\\\midrule
Mean observation weights & 4.45495 & 3.62351 & 0.06752 & 0.01387 \\
Mean direction loadings & 4.37874 & 3.61249 & $-0.00870$ & 0.00285 \\
Mean proportions & 4.38590 & 3.61381 & $-0.00153$ & 0.00417 \\
Mean scales & 4.38166 & 3.60847 & $-0.00577$ & $-0.00117$ \\
Both source means & 4.44595 & 3.62610 & 0.05852 & 0.01647 \\
\midrule
Shifted direction indices & 4.48935 & 3.64873 & 0.10192 & 0.03910 \\
Shifted observation indices & 4.39192 & 3.61082 & 0.00449 & 0.00118 \\
Masked response features & 4.44060 & 3.65544 & 0.05316 & 0.04581 \\
\midrule
Flux channel & 4.56669 & 3.73309 & 0.17926 & 0.12346 \\
Reference channel & 4.55124 & 3.67859 & 0.16381 & 0.06896 \\
Initial fit channel & 4.45425 & 3.64437 & 0.06682 & 0.03474 \\
Adaptive mixing & 4.38743 & 3.60963 & -- & -- \\
\bottomrule\end{tabular*}
\end{table}
\begin{table}[!htbp]\centering\small\setlength{\tabcolsep}{2.6pt}
\caption{Final output replacements for shared mixing on confirmation. Internal messages and the source-trained network are held fixed.}\label{tab:sintervene}
\begin{tabular*}{\linewidth}{@{\extracolsep{\fill}}lrrrr@{}}\toprule
Intervention & Error, 2 (\%) & Error, 6 (\%) & $\Delta_2$ & $\Delta_6$\\\midrule
Both source means & 4.23215 & 3.57278 & 0.04357 & 0.00813 \\
Mean observation weights & 4.23397 & 3.57431 & 0.04539 & 0.00967 \\
Mean direction scales & 4.18138 & 3.56239 & $-0.00719$ & $-0.00226$ \\
\textbf{Shared mixing} & \textbf{4.18857} & \textbf{3.56465} & \textbf{--} & \textbf{--} \\
\bottomrule\end{tabular*}
\end{table}

For the geometric check, normalize the 15 adaptively mixed columns on the support to unit RMS. For each, fit an unpenalized least-squares approximation from the retained columns and the columns formed with source mean proportions. The mean relative residuals of 1.02\% and 1.14\% describe overlap in the observed design. This computation has no query labels and supplies no training signal.
\clearpage
\subsection{Separating the scale and the composition of a direction}\label{sec:srules}

Tables~\ref{tab:sfree} and \ref{tab:scomparisons} pair scores within each batch by material, temperature, budget and initialization after averaging over common queries and support draws. The observation networks share an architecture and training objective, with parameters fitted separately. In the four training conditions both message paths are active. A shared scale or mixture is learned across source tasks. A shared mixture constrains only the final composition. When the scale is adaptive, its calculation still uses task-dependent proportions.

\begin{table}[!htbp]\centering\small\setlength{\tabcolsep}{2.3pt}
\caption{Reduction in error when final scales are allowed to vary during training. $n$ counts curves. $\Delta$ is shared minus adaptive scale error in percentage points with the indicated mixing rule. The interval resamples six materials. $m$ and $s$ count improvements across six materials and three initializations. Min is the smallest mean reduction after omitting one material.}\label{tab:sfree}
\begin{tabular*}{\linewidth}{@{\extracolsep{\fill}}lrlrrrrrr@{}}\toprule
Batch & $n$ & Mixture & $\Delta$ & 2.5\% & 97.5\% & $m$ & $s$ & Min\\\midrule
First & 2 & Shared & 0.05346 & 0.02419 & 0.08545 & 6 & 3 & 0.04154 \\
First & 2 & Adaptive & 0.04292 & 0.02216 & 0.06529 & 6 & 3 & 0.03468 \\
First & 6 & Shared & 0.03723 & 0.02100 & 0.05287 & 6 & 3 & 0.03159 \\
First & 6 & Adaptive & 0.03592 & 0.02257 & 0.04851 & 6 & 3 & 0.03214 \\
\midrule
Second & 2 & Shared & 0.05466 & 0.02926 & 0.07881 & 6 & 3 & 0.04462 \\
Second & 2 & Adaptive & 0.04689 & 0.01970 & 0.07195 & 5 & 3 & 0.03757 \\
Second & 6 & Shared & 0.03444 & 0.01767 & 0.05072 & 6 & 3 & 0.02955 \\
Second & 6 & Adaptive & 0.03419 & 0.01986 & 0.04804 & 6 & 3 & 0.02977 \\
\midrule
Third & 2 & Shared & 0.04050 & 0.01652 & 0.06620 & 6 & 3 & 0.02958 \\
Third & 2 & Adaptive & 0.03373 & 0.01332 & 0.05413 & 5 & 3 & 0.02717 \\
Third & 6 & Shared & 0.03361 & 0.01660 & 0.05199 & 6 & 3 & 0.02608 \\
Third & 6 & Adaptive & 0.03262 & 0.01984 & 0.04587 & 6 & 3 & 0.02766 \\
\bottomrule\end{tabular*}
\end{table}

\begin{table}[!htbp]\centering\small\setlength{\tabcolsep}{2pt}
\caption{Related changes in error, in percentage points. Positive values favor the change specified below. Each column compares two models within a batch and budget.}\label{tab:scomparisons}
\begin{tabular*}{\linewidth}{@{\extracolsep{\fill}}lrrrrrr@{}}\toprule
Batch & $n$ & Mixture I & Mixture II & Scale, matched & Messages & Response\\\midrule
First & 2 & $-0.00705$ & $-0.01759$ & 0.04298 & 0.00154 & $-0.01968$ \\
First & 6 & $-0.00490$ & $-0.00621$ & 0.02571 & 0.00210 & 0.00118 \\
Second & 2 & $-0.01142$ & $-0.01920$ & 0.05038 & 0.00096 & $-0.01030$ \\
Second & 6 & $-0.00615$ & $-0.00640$ & 0.02325 & 0.00077 & 0.00032 \\
Third & 2 & $-0.00746$ & $-0.01424$ & 0.03037 & $-0.00504$ & $-0.00899$ \\
Third & 6 & $-0.00635$ & $-0.00734$ & 0.02359 & 0.00286 & $-0.00038$ \\
\bottomrule\end{tabular*}
\end{table}

In Table~\ref{tab:scomparisons}, Mixture I and II allow the final proportions to vary at shared and adaptive scales, respectively. The next column allows scales to vary at shared proportions after matching the trace of each final fit as in Section S10. The last two columns use adaptive mixing. They restore both messages with local features retained, or replace direct responses by conditional responses with both messages active. All differences use unrounded means. These retrospective comparisons reuse the same materials and nested budgets. The stability counts summarize related settings.
\clearpage
\section{Conditional effective dimension and weight concentration}
Write $G=X^\top WX$ for the final weighted Gram matrix. The effective dimension $\nu$ sums the diagonal of $(G+I)^{-1}G$. The last 15 entries contribute $\nu_D$. SD is the standard deviation across row weights and $f_w=1/\operatorname{mean}_t(w_t^2)$. Uniform weights give $f_w=1$. Smaller values indicate concentration. This index is descriptive because rows on one curve are correlated. The mean scale $\bar a$ averages $a_j$ across shifts. Each quantity is computed before averaging across tasks.
\begin{table}[!htbp]\centering\small\setlength{\tabcolsep}{2.6pt}
\caption{Conditional dimensions and allocation summaries on the first two batches before matching.}\label{tab:sbaseinfo}
\begin{tabular*}{\linewidth}{@{\extracolsep{\fill}}lrrrrrr@{}}\toprule
Method & $n$ & $\nu$ & $\nu_D$ & SD & $f_w$ & $\bar a$\\\midrule
Residual weighting & 2 & 74.349 & 9.099 & 0.809 & 0.606 & 3.718 \\
Residual weighting & 6 & 78.795 & 9.068 & 0.829 & 0.595 & 3.718 \\
Cross-curve weighting & 2 & 75.122 & 9.393 & 0.888 & 0.560 & 3.968 \\
Cross-curve weighting & 6 & 79.679 & 9.374 & 0.900 & 0.554 & 3.968 \\
Direct responses & 2 & 76.341 & 11.101 & 0.901 & 0.554 & 11.889 \\
Direct responses & 6 & 82.414 & 12.264 & 0.917 & 0.544 & 15.215 \\
In-fit residual groups & 2 & 76.665 & 11.588 & 0.891 & 0.559 & 8.977 \\
In-fit residual groups & 6 & 80.899 & 11.487 & 0.917 & 0.545 & 8.883 \\
Cross-curve groups & 2 & 76.707 & 11.599 & 0.891 & 0.559 & 8.959 \\
Cross-curve groups & 6 & 81.749 & 11.973 & 0.919 & 0.545 & 9.900 \\
Observations only & 2 & 74.837 & 9.452 & 0.848 & 0.584 & 4.072 \\
Observations only & 6 & 79.569 & 9.454 & 0.875 & 0.567 & 4.072 \\
Directions only & 2 & 67.092 & 10.147 & 0.000 & 1.000 & 10.916 \\
Directions only & 6 & 72.475 & 12.075 & 0.000 & 1.000 & 16.827 \\
Shared mixing & 2 & 76.261 & 11.276 & 0.892 & 0.559 & 10.704 \\
Shared mixing & 6 & 82.351 & 12.797 & 0.836 & 0.592 & 14.792 \\
Adaptive mixing & 2 & 76.394 & 11.407 & 0.903 & 0.552 & 11.158 \\
Adaptive mixing & 6 & 82.166 & 12.791 & 0.814 & 0.603 & 15.698 \\
\bottomrule\end{tabular*}
\end{table}

With two curves, adaptive mixing has a larger mean effective dimension than ordinary weighting. The two rules also allocate different fractions of that dimension to the last 15 columns. These observations motivate controlling the total trace and examining the remaining directional differences separately.

\clearpage
\subsection{The same diagnostics on confirmation}
\begin{table}[!htbp]\centering\small\setlength{\tabcolsep}{2.6pt}
\caption{Confirmation before matching. Fixed directions share both mixture and scale across budgets and frequencies. Mean direction scales use a separate average for each budget, frequency and initialization. Grouped and direct controls share the mixture.}\label{tab:slastinfo}
\begin{tabular*}{\linewidth}{@{\extracolsep{\fill}}lrrrrrr@{}}\toprule
Method & $n$ & $\nu$ & $\nu_D$ & SD & $f_w$ & $\bar a$\\\midrule
Residual weighting & 2 & 74.604 & 9.086 & 0.813 & 0.604 & 3.718 \\
Residual weighting & 6 & 78.944 & 9.062 & 0.831 & 0.593 & 3.718 \\
Cross-curve weighting & 2 & 75.343 & 9.374 & 0.892 & 0.558 & 3.968 \\
Cross-curve weighting & 6 & 79.843 & 9.370 & 0.902 & 0.553 & 3.968 \\
Direct responses & 2 & 76.835 & 11.343 & 0.906 & 0.551 & 11.147 \\
Direct responses & 6 & 82.963 & 12.649 & 0.903 & 0.552 & 13.977 \\
In-fit residual groups & 2 & 76.887 & 11.650 & 0.886 & 0.562 & 9.283 \\
In-fit residual groups & 6 & 80.954 & 11.554 & 0.909 & 0.550 & 9.125 \\
Cross-curve groups & 2 & 76.152 & 10.849 & 0.886 & 0.562 & 9.141 \\
Cross-curve groups & 6 & 81.543 & 11.669 & 0.915 & 0.547 & 10.365 \\
Loss and direction scales & 2 & 68.998 & 9.944 & 0.186 & 0.926 & 9.494 \\
Loss and direction scales & 6 & 74.753 & 12.094 & 0.187 & 0.926 & 14.516 \\
Fixed directions with messages & 2 & 75.504 & 9.490 & 0.936 & 0.535 & 4.076 \\
Fixed directions with messages & 6 & 80.252 & 9.543 & 0.870 & 0.571 & 4.076 \\
Mean direction scales & 2 & 77.235 & 12.168 & 0.893 & 0.559 & 11.565 \\
Mean direction scales & 6 & 82.943 & 13.282 & 0.835 & 0.592 & 15.629 \\
Mean observation weights & 2 & 75.861 & 11.224 & 0.909 & 0.549 & 10.536 \\
Mean observation weights & 6 & 81.888 & 12.779 & 0.940 & 0.532 & 14.775 \\
Shared mixing & 2 & 76.423 & 11.222 & 0.893 & 0.559 & 10.536 \\
Shared mixing & 6 & 82.500 & 12.781 & 0.835 & 0.592 & 14.775 \\
\bottomrule\end{tabular*}
\end{table}
A scalar multiplier $\lambda$ of the identity penalty is selected separately for each support and each rule. Take eigenvalues $\xi_i$ of $G$ and solve $\sum_i\xi_i/(\xi_i+\lambda)=\nu_{\rm init}$ by bisection on a log scale. The target is the conditional trace of the original preliminary model on exactly that support. This adjustment keeps the candidate bank, normalization, learned allocation and support data fixed. Across the recorded checks the absolute trace discrepancy was below $7.1\times10^{-11}$.

A matched comparison describes a modified final fit with the existing network. It does not train a new network under the trace constraint. Since the reference, features and weights depend on support outcomes, the trace cannot count all fitted degrees of freedom in the complete procedure.

\clearpage
\subsection{Paired comparisons after trace matching}
\begin{table}[!htbp]\centering\small\setlength{\tabcolsep}{2.6pt}
\caption{Matched error differences in percentage points. The first pair uses adaptive mixing as the reference, the last pair uses shared mixing. Here the grouped and direct comparators use adaptive proportions throughout.}\label{tab:sdfgaps}
\begin{tabular*}{\linewidth}{@{\extracolsep{\fill}}lrrrr@{}}\toprule
Comparator & First two, 2 & First two, 6 & Third, 2 & Third, 6\\\midrule
Residual weighting & 0.04983 & 0.03583 & 0.05056 & 0.04084 \\
Cross-curve weighting & 0.02274 & 0.02447 & 0.02807 & 0.02962 \\
Meta-Weight-Net & 0.05165 & 0.02614 & 0.04923 & 0.02813 \\
Log-loss weighting & 0.03584 & 0.01685 & 0.03519 & 0.01887 \\
Validation gradient & 0.06917 & 0.03100 & 0.06466 & 0.03291 \\
Full gradient weights & 0.65337 & 0.36253 & 0.69360 & 0.34940 \\
Direct responses & $-0.02040$ & 0.00374 & $-0.00094$ & 0.00763 \\
Observations only & 0.01424 & 0.01788 & 0.01855 & 0.02267 \\
Directions only & 0.03180 & 0.00155 & 0.03655 & 0.00512 \\
Fixed directions with messages & 0.02520 & 0.01995 & 0.03037 & 0.02359 \\
In-fit residual groups & 0.00010 & 0.00540 & 0.01749 & 0.01096 \\
Cross-curve groups & $-0.01796$ & $-0.00813$ & $-0.00537$ & $-0.00374$ \\
Adaptive mixing & 0.00000 & 0.00000 & 0.01485 & 0.00586 \\
Shared mixing & $-0.02148$ & $-0.00453$ & 0.00000 & 0.00000 \\
\bottomrule\end{tabular*}
\end{table}
\begin{table}[!htbp]\centering\small\setlength{\tabcolsep}{2.6pt}
\caption{Confirmation after matching with shared proportions also imposed on the comparison networks. Errors are in percent, differences in percentage points.}\label{tab:ssens}
\begin{tabular*}{\linewidth}{@{\extracolsep{\fill}}lrrrr@{}}\toprule
Comparator & Error, 2 & $\Delta_2$ & Error, 6 & $\Delta_6$\\\midrule
Loss and direction scales & 4.32899 & 0.01152 & 3.67644 & 0.00003 \\
Direct responses & 4.31680 & $-0.00067$ & 3.68223 & 0.00582 \\
In-fit residual groups & 4.34190 & 0.02442 & 3.69298 & 0.01656 \\
Cross-curve groups & 4.30605 & $-0.01142$ & 3.67712 & 0.00071 \\
Mean observation weights & 4.33648 & 0.01901 & 3.68014 & 0.00373 \\
Mean direction scales & 4.31664 & $-0.00084$ & 3.67611 & $-0.00030$ \\
Both source means & 4.33792 & 0.02045 & 3.68011 & 0.00370 \\
Shared mixing & 4.31748 & 0.00000 & 3.67641 & 0.00000 \\
\bottomrule\end{tabular*}
\end{table}

The shared loss-and-scale model comes within 0.00003 points at six curves after matching. This contrast is much smaller than the difference without matching. Assigning a single cause to the original difference would require stronger control of the full penalty matrix.

\clearpage
\section{Other targets and additional records}
For a native field $H$ define full-field error as $100\norm{\widehat H-H}/\norm H$ and peak error as $100|\norm{\widehat H}_\infty-\norm H_\infty|/\norm H_\infty$. The last pair gives the absolute RMS of the ripple error $\mathcal R_L(\widehat H-H)$ in A/m. The first four columns are percentages. All averages use the same hierarchy as the main score.
\begin{table}[!htbp]\centering\footnotesize\setlength{\tabcolsep}{2.6pt}
\caption{Other prediction targets on the first two batches.}\label{tab:searly}
\begin{tabular*}{\linewidth}{@{\extracolsep{\fill}}lrrrrrr@{}}\toprule
Method & Field, 2 & Field, 6 & Peak, 2 & Peak, 6 & RMS, 2 & RMS, 6\\\midrule
Preliminary readout & 10.0173 & 7.8549 & 3.7280 & 2.2969 & 0.0751 & 0.0598 \\
Residual weighting & 9.8423 & 7.6524 & 3.6365 & 2.2464 & 0.0708 & 0.0561 \\
Cross-curve weighting & 9.8387 & 7.6574 & 3.6363 & 2.2447 & 0.0701 & 0.0560 \\
Meta-Weight-Net & 9.8390 & 7.6454 & 3.6539 & 2.2538 & 0.0713 & 0.0567 \\
Validation gradient & 9.8465 & 7.6560 & 3.6575 & 2.2508 & 0.0717 & 0.0569 \\
Adaptive mixing & 9.8338 & 7.6361 & 3.6211 & 2.2536 & 0.0694 & 0.0552 \\
Cross-curve groups & 9.8262 & 7.6304 & 3.6184 & 2.2468 & 0.0693 & 0.0551 \\
Shared mixing & 9.8302 & 7.6307 & 3.6154 & 2.2522 & 0.0690 & 0.0550 \\
\bottomrule\end{tabular*}
\end{table}
\begin{table}[!htbp]\centering\footnotesize\setlength{\tabcolsep}{2.6pt}
\caption{Other prediction targets on the confirmation batch. Grouped weights use shared mixing.}\label{tab:slater}
\begin{tabular*}{\linewidth}{@{\extracolsep{\fill}}lrrrrrr@{}}\toprule
Method & Field, 2 & Field, 6 & Peak, 2 & Peak, 6 & RMS, 2 & RMS, 6\\\midrule
Residual weighting & 9.2758 & 7.7049 & 3.3430 & 2.2639 & 0.0669 & 0.0547 \\
Cross-curve weighting & 9.2725 & 7.7099 & 3.3432 & 2.2604 & 0.0663 & 0.0545 \\
Meta-Weight-Net & 9.2721 & 7.6973 & 3.3581 & 2.2720 & 0.0675 & 0.0553 \\
Validation gradient & 9.2821 & 7.7085 & 3.3694 & 2.2717 & 0.0678 & 0.0556 \\
Adaptive mixing & 9.2672 & 7.6902 & 3.3479 & 2.2763 & 0.0656 & 0.0537 \\
Cross-curve groups & 9.2547 & 7.6889 & 3.3266 & 2.2700 & 0.0654 & 0.0538 \\
Shared mixing & 9.2611 & 7.6835 & 3.3307 & 2.2701 & 0.0653 & 0.0535 \\
Mean direction scales & 9.2524 & 7.6776 & 3.3336 & 2.2779 & 0.0653 & 0.0535 \\
\bottomrule\end{tabular*}
\end{table}

A trace can have a small period contrast error and a large mean offset. Adding a constant to a prediction leaves the primary metric unchanged. Full-field and peak errors therefore test aspects of model performance that the ripple objective does not directly constrain.

\clearpage
\subsection{Frequency and length checks}
The original model with adaptive mixing is applied to all of the additional groups. Each comparison below gives the comparator error, model error and difference at two curves and then at six. A positive difference favors adaptive mixing. The new 800 kHz records come from N27 and N49.
\begin{table}[!htbp]\centering\footnotesize\setlength{\tabcolsep}{2.6pt}
\caption{Cross-curve weighting as the comparator. Errors are in percent and differences in percentage points.}\label{tab:scross}
\begin{tabular*}{\linewidth}{@{\extracolsep{\fill}}lrrrrrr@{}}\toprule
Cohort & Ref., 2 & Model, 2 & $\Delta_2$ & Ref., 6 & Model, 6 & $\Delta_6$\\\midrule
500 kHz, first replay & 4.1839 & 4.1606 & 0.0233 & 3.5643 & 3.5301 & 0.0343 \\
500 kHz, second replay & 4.3294 & 4.3054 & 0.0240 & 3.5891 & 3.5492 & 0.0399 \\
800 kHz, six materials & 4.9671 & 4.9395 & 0.0276 & 4.1824 & 4.1683 & 0.0141 \\
800 kHz, three materials & 4.6668 & 4.6402 & 0.0266 & 3.5997 & 3.5893 & 0.0103 \\
800 kHz, new records & 3.9583 & 3.9196 & 0.0387 & 3.2276 & 3.2108 & 0.0168 \\
500 kHz, short & 10.2899 & 10.2243 & 0.0656 & 8.8761 & 8.7682 & 0.1079 \\
800 kHz, short & 13.3242 & 13.4207 & $-0.0965$ & 11.0884 & 10.9544 & 0.1340 \\
\bottomrule\end{tabular*}
\end{table}
\begin{table}[!htbp]\centering\footnotesize\setlength{\tabcolsep}{2.6pt}
\caption{The Meta-Weight-Net adaptation as the comparator, using the same queries and draws.}\label{tab:sother}
\begin{tabular*}{\linewidth}{@{\extracolsep{\fill}}lrrrrrr@{}}\toprule
Cohort & Ref., 2 & Model, 2 & $\Delta_2$ & Ref., 6 & Model, 6 & $\Delta_6$\\\midrule
500 kHz, first replay & 4.2534 & 4.1606 & 0.0928 & 3.6004 & 3.5301 & 0.0703 \\
500 kHz, second replay & 4.4189 & 4.3054 & 0.1135 & 3.6299 & 3.5492 & 0.0807 \\
800 kHz, six materials & 5.0000 & 4.9395 & 0.0605 & 4.2057 & 4.1683 & 0.0373 \\
800 kHz, three materials & 4.7021 & 4.6402 & 0.0619 & 3.6254 & 3.5893 & 0.0360 \\
800 kHz, new records & 3.9968 & 3.9196 & 0.0772 & 3.2473 & 3.2108 & 0.0365 \\
500 kHz, short & 10.4337 & 10.2243 & 0.2094 & 8.9860 & 8.7682 & 0.2178 \\
800 kHz, short & 13.3358 & 13.4207 & $-0.0849$ & 11.2212 & 10.9544 & 0.2668 \\
\bottomrule\end{tabular*}
\end{table}
The replays were available during earlier development. The new records at 800 kHz are informative about repeated calibrations but contain too few materials for the six-material uncertainty analysis. Short-record comparisons change both input coverage and material composition.

\clearpage
\section{Numerical checks and computation time}
The training cache stores the upper triangle of the query Gram matrix in single precision. Local features and links are cached in half precision before conversion to single precision. The normal equations and query quadratic forms use double precision. Dense source evaluations at both frequencies and budgets agreed with the compressed evaluation to within $2.0\times10^{-5}$ percentage points in the four numerical checks.

A centered difference with step $10^{-4}$ checks the directional derivative of the source loss separately for weights and loadings, keeping the support features fixed. For the weight perturbation, automatic differentiation gave $-0.4689780088$ and finite differences gave $-0.4689779929$. For the loading perturbation the corresponding values were $-0.0395778591$ and $-0.0395778528$. The check concerns the differentiable solve and evaluation. It does not differentiate through data preparation.

\begin{table}[!htbp]\centering\footnotesize\setlength{\tabcolsep}{2.6pt}
\caption{Median elapsed time in milliseconds for one support fit followed by one query. Total is measured directly. The medians of individual stages need not sum to it.}\label{tab:stiming}
\begin{tabular*}{\linewidth}{@{\extracolsep{\fill}}lrrrrrrrr@{}}\toprule
Method & $n$ & Ref. & Initial & Bank & Solve & Support & Query & Total\\\midrule
Residual weighting & 2 & 2.70 & 54.16 & 14.03 & 3.80 & 74.65 & 4.30 & 79.47 \\
Residual weighting & 6 & 10.39 & 104.72 & 16.99 & 4.95 & 137.29 & 4.25 & 141.50 \\
Adaptive mixing & 2 & 2.76 & 54.01 & 13.91 & 3.63 & 74.13 & 4.25 & 78.38 \\
Adaptive mixing & 6 & 10.33 & 104.92 & 17.00 & 4.78 & 136.97 & 4.20 & 141.17 \\
Shared mixing & 2 & 2.73 & 53.45 & 13.88 & 3.90 & 74.04 & 4.28 & 78.54 \\
Shared mixing & 6 & 10.51 & 105.32 & 16.95 & 5.05 & 138.38 & 4.23 & 142.65 \\
\bottomrule\end{tabular*}
\end{table}
Timing uses the example in Section S7 with two or six curves on a GeForce RTX 3080 running PyTorch 2.7.0 with CUDA 12.8. After three warm-up iterations, 15 repetitions synchronize the GPU at each boundary. Reference includes fitting and input scaling. Initial includes omitted-curve fits and compression. Bank includes the conditional responses. Solve includes both networks and the last regression. Input descriptors are prepared from the flux in advance. File access and construction of these raw descriptors are excluded. All three methods use the common preparation. The timings are illustrative and do not estimate end-to-end measurement latency.
\clearpage
\section{Heat conduction in a composite plate}\label{sec:platephysics}
\subsection{Fields, material layouts and loads}
The plate provides a controlled example of a correction inside a differentiable solver \cite{bar,um}. All quantities are dimensionless. A unit square contains $N\times N$ blocks, with $N=16$ and $h=1/N$. In block $i$ the conductivity $k_i$ and source $f_i$ are constant. Temperature vanishes on the outer boundary. The interior and contact equations are
\begin{equation}
 -\nabla\!\cdot(k_i\nabla u_i)+8u_i=f_i,\qquad
 -k_i\nabla u_i\cdot n_i=(u_i-u_j)/R_e(s)=-j_{j,n}.
\end{equation}
Here $n_i$ is the outward normal and $j_{j,n}$ the outward flux of the neighboring block. The face coordinate $s$ runs from $-1/2$ to $1/2$. Contact area and position both affect heat flow \cite{cooper,laraqi}. The central profile has resistance $R_b=0.003$ over a strip of width $w=\min(q_i,q_j)$ and $R_g=0.15$ elsewhere. The end profile places half the width at either end. Uniform contact has constant conductance $w/R_b+(1-w)/R_g$. The target $y$ contains the 256 block means.

For each layout, two independent standard normal arrays are smoothed with reflecting Gaussian filters. Their widths in grid units are uniform on $[0.55,1.60]$ and $[0.45,1.30]$. Each array is standardized to zero mean and unit population variance, then mapped by $z\mapsto\tanh(0.8z)$. The resulting arrays give $k_i=2^{0.5+1.5z_{k,i}}$ and $q_i=(1+z_{q,i})/2$. At block center $x_i$ a localized load is
\begin{equation}
 g_i=\exp[-\norm{x_i-c}_2^2/(2\sigma^2)],\qquad
 f_i=0.05+0.95\,g_i/\operatorname{mean}_j g_j .
\end{equation}
Training uses a uniform unit source and a localized source with $c=(0.28,0.42)$ and $\sigma=0.18$. Each query source draws both coordinates independently from $[0.12,0.88]$ and its width from $[0.070,0.14]$, all uniformly. The predictor receives the layout, contact law and source. It has no access to query temperatures.

\subsection{A common comparison of two fields}
Let $D$ take one oriented temperature drop per face, with the interior temperature alone on an exterior face. For $b_e=(1/k_i+1/k_j)/2$, two orders of combining material and contact resistance give
\begin{equation}
 g_0=\frac{w}{b_e+NR_b}+\frac{1-w}{b_e+NR_g},\qquad
 g_1=\left(b_e+\frac{N}{w/R_b+(1-w)/R_g}\right)^{-1}.
\end{equation}
The diagonal $W$ has entries $W_e=(g_0+g_1)/2$ internally and $2k_i$ on the boundary. These entries are the same for all three contact profiles at a given width. For $F=h^2 f$ the coarse temperature and the operation used in training are
\begin{equation}
 K=D\tr WD+8h^2 I,\qquad u_0=K^{-1}F,\qquad
 \mathcal H z=(W^{1/2}Dz,\sqrt{8}\,h z).
\end{equation}
For eight training fields indexed by $a$, take $\mathcal O_a=I$ for the temperature loss or $\mathcal O_a=\mathcal H_a$ for the energy loss. The denominator fixes the loss at one for the coarse solution.
\begin{equation}\label{eq:heatloss}
 \mathcal L_{\mathcal O}=
 \frac{\sum_a\norm{\mathcal O_a(\hat y_a-y_a)}_2^2/\norm{y_a}_2^2}
 {\sum_a\norm{\mathcal O_a(u_{0,a}-y_a)}_2^2/\norm{y_a}_2^2}.
\end{equation}

\clearpage
\subsection{Where a learned gain can act}
A port denotes one side of a face. The matrix $Z$ copies a face current to its ports with outward signs. Define the diagonal port resistance $H_{i,e}=1/(2k_i)+(W_e^{-1}-b_e)/2$ and $\gamma_e=(g_1-g_0)/(g_1+g_0)$ internally. On the boundary these values are $1/(2k_i)$ and zero. With $c_i=(\log_2 k_i-0.5)/1.5$, the input at a port is
\begin{equation}
 x_{i,e}=(c_i,c_j,2w-1,2\gamma_e,|c_i-c_j|,0)
 \quad\text{or}\quad (c_i,0,0,0,0,1).
\end{equation}
The second vector denotes the boundary. One network of widths $6,32,32,5$ with Gaussian error linear units produces $p_{i,e,0},\ldots,p_{i,e,4}$, indexed from zero through four. For ports $r,t$ of a block, put $a_r=(k_iH_{i,r})^{-1/2}$ and omit $i$ on the right. Its symmetric resistance correction is
\begin{equation}
 (C_i)_{rt}=\begin{cases}
 -a_r^2/6+\gamma_r p_{r,0}/(1-\gamma_r^2), &r=t,\\
 -a_r a_t/6+0.1(p_{r,2}+p_{t,2}), &r,t\ \text{opposite},\\
 0.1(p_{r,1}+p_{t,1}), &r,t\ \text{adjacent}.
 \end{cases}
\end{equation}
For normalized currents in left, right, upper, lower order, $U_i$ reconstructs tangential slopes. Let $J$ take the difference between opposite sides of each face, using the interior value at the boundary. The three alternatives for $L$ are listed in the order used in Table~\ref{tab:plategroups}.
\begin{equation}
 U_i=\frac1{2k_i}\begin{pmatrix}
 0&0&-1&1\\0&0&-1&1\\-1&1&0&0\\-1&1&0&0
 \end{pmatrix} H_i^{-1/2},\qquad
 L\in\{SJU,\,J D_{\rm out} U,\,JU D_{\rm in}\}.
\end{equation}
The gain $d=1+0.35\tanh p_4$ can multiply each current ($D_{\rm in}$), each reconstructed slope ($D_{\rm out}$) or the mismatch via the face average ($S$). For $\eta=0.5+0.45\tanh p_3$, the face coupling uses the mean $\langle\eta\rangle_e$ and a normalized second moment $m_e$ specified in Section~\ref{sec:platetests}.
\begin{equation}
 g_{m,e}=h\left(\frac{m_e}{R_b}+\frac{1-m_e}{R_g}\right),\qquad
 B_e=\frac{\langle\eta\rangle_e}{12(0.30/k_i+0.30/k_j+1/g_{m,e})}.
\end{equation}
At a boundary only $0.30/k_i$ remains in parentheses. Write $L=JR$ by repeating the shared gain on both sides when needed. For the block diagonal bounds $C-R\tr\bar B R$ and $C$, take $\bar B$ equal to $2B_e$ per interior port and $B_e$ per exterior port. Let $\rho_i$ be the largest absolute row sum of either bound on block $i$. Set $\Lambda_i=\sqrt{0.93/\max(0.93,\rho_i)}I_4$ and $\bar T=\Lambda(C-L\tr BL)\Lambda$. The bound follows from $(a-b)^2\leq 2(a^2+b^2)$.

Set $A=H^{1/2}Z$, $Q=AWD$, $G=K^{-1}$, $M=A(W-WDGD\tr W)A\tr$ and $v_0=Qu_0$. For $t=1,2,3$ the predictor evaluates
\begin{equation}\label{eq:heatiterations}
 b_t=\bar T v_{t-1},\qquad v_t=v_0-M b_t,\qquad
 u_t=u_0+GQ\tr b_t,\qquad \hat y=u_3 .
\end{equation}
Since $\mathcal H\tr\mathcal H=K$, the energy loss gradient with respect to $b_3$ for one field is $2Q(\hat y-y)/(Z_0\norm{y}_2^2)$, where $Z_0$ is the denominator in Eq.~\eqref{eq:heatloss}. The known operator returns a temperature discrepancy to the currents that the network can change.

\clearpage
\section{Paired comparisons on the plate}\label{sec:platetests}
\subsection{A fixed objective or a fixed gain position}
Each training group contains four consecutive layouts paired with both training loads. All placements start with the same parameters and predictions. The hidden layers use the default PyTorch linear initialization and the output layer starts at zero. Full-batch AdamW runs for 960 updates with weight decay $10^{-4}$, gradient norm clipped at one and learning rate $0.02[0.05+0.95(1+\cos(\pi t/959))/2]$ at $t=0,\ldots,959$. The final iterate is scored by averaging $100\norm{\hat y-y}_2/\norm{y}_2$ over fields. Relative reductions use the unrounded means.

The two batches use different layouts and localized sources. In batch 1 the seeds for training layouts, query layouts, query sources and network initialization are 63101--63220, 63301--63364, 63250 and 63500--63529. Batch 2 adds 1000 to each seed. Every fit in a batch uses the same $64\times32$ query grid. The smaller study used the first four training groups by index and fitted all six conditions with the explicit recurrence in Eq.~\eqref{eq:heatiterations}. The larger comparison uses the original energy fits. The studies share data and cannot be pooled as independent replications.

\begin{table}[!htbp]\centering\small\setlength{\tabcolsep}{3pt}
\caption{Relative temperature error (\%) for each group. Shared, slope and currents place the gain after the mismatch, on each reconstructed slope and on each contributing current, respectively.}\label{tab:plategroups}
\begin{tabular*}{\linewidth}{@{\extracolsep{\fill}}ccrrrrrr@{}}\toprule
&&\multicolumn{3}{c}{Temperature loss}&\multicolumn{3}{c}{Energy loss}\\
\cmidrule(lr){3-5}\cmidrule(l){6-8}
Batch & Group & Shared & Slope & Currents & Shared & Slope & Currents \\\midrule
1 & 1 & 0.06282 & 0.06437 & 0.04884 & 0.05767 & 0.05749 & 0.03879 \\
1 & 2 & 0.05178 & 0.05152 & 0.04427 & 0.04392 & 0.04399 & 0.03672 \\
1 & 3 & 0.05809 & 0.05966 & 0.04863 & 0.05004 & 0.04959 & 0.03763 \\
1 & 4 & 0.04823 & 0.04851 & 0.04047 & 0.04243 & 0.04242 & 0.03436 \\
2 & 1 & 0.05211 & 0.05116 & 0.04412 & 0.04426 & 0.04370 & 0.03558 \\
2 & 2 & 0.05806 & 0.05622 & 0.05046 & 0.05191 & 0.05194 & 0.04384 \\
2 & 3 & 0.05150 & 0.05112 & 0.04306 & 0.04391 & 0.04401 & 0.03681 \\
2 & 4 & 0.04966 & 0.04931 & 0.04296 & 0.04385 & 0.04377 & 0.03544 \\
\bottomrule\end{tabular*}
\end{table}

For each objective, subtract the error with current gains from the error with slope gains. The energy loss increased this difference by 0.00109 percentage points on average, with paired changes from $-0.00085$ to $0.00317$. The sign varies across groups. Each change can improve prediction without the two changes reinforcing each other in every fit.

\begin{table}[!htbp]\centering\small
\caption{Energy loss with 30 groups per batch. Errors are percentages. Reduction (\%) compares currents with slopes. The last columns bound the adjusted interval.}\label{tab:platefull}
\begin{tabular*}{\linewidth}{@{\extracolsep{\fill}}lrrrrrr@{}}\toprule
Batch & Shared & Slope & Currents & Reduction & Lower & Upper \\\midrule
1 & 0.04697 & 0.04697 & 0.03755 & 20.04 & 16.98 & 23.30 \\
2 & 0.04580 & 0.04603 & 0.03730 & 18.98 & 16.60 & 21.30 \\
\bottomrule\end{tabular*}
\end{table}

The current gain reduced error relative to the slope gain in all 30 groups of each batch. The paired bootstrap independently resampled groups, layouts and sources with replacement, retaining the pairing of predictions. The 20,000 draws used seeds 69363 and 69364. Percentiles 0.625 and 99.375 retain the original Bonferroni adjustment for four contrasts across the two batches.

\clearpage
\subsection{Changing the contact during training and at prediction}
The normalized second moment weight is $m_e=12\int_{-1/2}^{1/2}s^2 a_e(s)\,\dd s$. The function $a_e$ equals one on the conducting strip and zero elsewhere. Uniform contact takes $a_e=w$ everywhere. For the central, end and uniform profiles the weights are respectively
\begin{equation}
 m_{\rm center}=w^3,\qquad m_{\rm ends}=1-(1-w)^3,\qquad m_{\rm uniform}=w .
\end{equation}
For each profile the training and query temperatures reflect the actual contact. The central approximation uses $w^3$ inside the solver. Prediction alone can switch the coupling $B$ and its associated stability scaling to the matched value, leaving the network parameters unchanged. A separate fit uses the matched value from the first update. The coarse solver, input features and optimization schedule stay fixed.

The 12 paired groups share 40 query layouts and 16 localized sources across profiles. Seeds for training and query layouts are 680100--680147 and 680148--680187. The source seed is 685100 and initialization seeds are 68600--68611. In Table~\ref{tab:plateprofiles} the first two rows hold the network fixed and rows two and three hold the geometry at prediction fixed.

\begin{table}[!htbp]\centering\small\setlength{\tabcolsep}{3pt}
\caption{Relative temperature error (\%) for two placements and two reference resolutions. With a central strip all three schedules coincide at 0.03819\% for currents and 0.04471\% for shared gains on the original reference.}\label{tab:plateprofiles}
\begin{tabular*}{\linewidth}{@{\extracolsep{\fill}}lllrrrr@{}}\toprule
&\multicolumn{2}{c}{Moment in solver}&\multicolumn{2}{c}{Original}&\multicolumn{2}{c}{Refined subset}\\
\cmidrule(lr){2-3}\cmidrule(lr){4-5}\cmidrule(l){6-7}
Gain & Training & Prediction & Ends & Uniform & Ends & Uniform \\\midrule
Currents & Central & Central & 0.17760 & 0.10555 & 0.17776 & 0.10548 \\
Currents & Central & Matched & 0.70565 & 0.44493 & 0.70611 & 0.44500 \\
Currents & Matched & Matched & 0.10391 & 0.06682 & 0.10392 & 0.06676 \\
\midrule
Shared & Central & Central & 0.19630 & 0.10618 & 0.19644 & 0.10611 \\
Shared & Central & Matched & 0.66481 & 0.47951 & 0.66524 & 0.47958 \\
Shared & Matched & Matched & 0.14561 & 0.06979 & 0.14561 & 0.06973 \\
\bottomrule\end{tabular*}
\end{table}

For both noncentral profiles, all 12 current-gain fits gave lower error with matched training than with the central approximation throughout. Substitution after training increased error in all 12. The shared-gain results give the same ordering in the mean. Changing $B$ changes the state in Eq.~\eqref{eq:heatiterations} before the next correction, even with identical network parameters.

\subsection{What the local example establishes}
For a block with nominal outward currents $j$ on its left, right, upper and lower faces, define the fraction of the magnitude lost on taking differences as
\begin{equation}
 1-\frac{|j_l-j_r|+|j_u-j_d|}{\sum_{p\in\{l,r,u,d\}}|j_p|}.
\end{equation}
The diagnostic excludes total magnitudes below $10^{-12}$. The fraction was below one third for 99.43\% and 99.48\% of block and load combinations. Exact cancellation illustrates a difference in what the two models can represent. The field errors establish a gain from moving the correction. They cannot identify recovery of the individual physical currents.

\clearpage
\subsection{Sensitivity to the reference temperature}
The absolute errors are small, so the numerical accuracy of the temperature labels matters. For a fixed layout, let $\mathcal S$ map the source $F$ to exact block means. A temperature approximation and a flux approximation give symmetric response matrices $L_0$ and $U_0$ with $L_0\preceq\mathcal S\preceq U_0$ in quadratic form. The temperature space is continuous within each block and permits jumps at contacts. The flux space enforces opposite normal components on either side of every contact. The temperature trial functions give a lower bound on the maximum potential functional. The flux trial functions give an upper bound on its complementary minimum.

With tensor-product temperatures of degree $p$, the flux degree is $p$ in the component direction and $p-1$ transversely. The two central-strip batches use $p=7$ with retained ranks $(44,15)$. The three-profile study uses $p=5$ and ranks $(28,11)$. In Table~\ref{tab:plateprofiles} the refined columns replace the reference temperatures on six of the 40 layouts per profile while keeping every prediction fixed.

The midpoint $C_0=(L_0+U_0)/2$ gives the reference $y=C_0 F$. Set $\Delta=U_0-L_0$. The order bounds imply $|a\tr(\mathcal S-C_0)F|\leq\sqrt{(a\tr\Delta a)(F\tr\Delta F)}/2$ for any unit vector $a$, hence
\begin{equation}
 \frac{\norm{\mathcal S F-y}_2}{\norm y_2}
 \le r=\frac{\sqrt{\lambda_{\max}(\Delta)F\tr\Delta F}}{2\norm y_2}.
\end{equation}
For $r<1$ and a reported percentage error $e$, the triangle inequality gives
\begin{equation}
 \frac{\max(0,e-100r)}{1+r}\le e_{\rm exact}\le\frac{e+100r}{1-r}.
\end{equation}
For each field, assigning the upper endpoint to current gains and the lower endpoint to slope gains still gives reductions of 19.90\% and 18.83\% after averaging in the two 30-group comparisons. These bounds apply to the fitted predictors. Training on perturbed labels could also change the weights.
\begin{singlespace}
\begingroup\small\setlength{\bibsep}{1.65pt plus .4pt minus .25pt}

\endgroup
\end{singlespace}